\documentclass[10pt,journal]{IEEEtran}
\usepackage[margin=19mm]{geometry}
\usepackage[T1]{fontenc}
\usepackage[utf8]{inputenc}
\usepackage{lmodern}
\usepackage{amsmath,amssymb,amsthm,mathtools}
\usepackage{booktabs,tabularx,array,graphicx,microtype}
\usepackage{tikz,algorithm,algpseudocode}
\usepackage[numbers,sort&compress]{natbib}
\usepackage{url}
\usepackage{xurl}
\usepackage{hyperref}
\hypersetup{colorlinks=true,linkcolor=black,citecolor=black,urlcolor=blue,pdftitle={PHYBORA: A Physics-Derived Benchmark Generator for Optimization Regime Analysis}}
\graphicspath{{figures/}}
\usetikzlibrary{arrows.meta,positioning,fit}
\newtheorem{proposition}{Proposition}
\newtheorem{corollary}{Corollary}
\newcommand{\Om}{\Omega}

\newcommand{\indic}{\mathbb{I}}
\newcommand{\PH}{\textnormal{PHYBORA}}
\title{PHYBORA: A Physics-Derived Benchmark Generator for Optimization Regime Analysis}
\author{
Rohit Salgotra\\
AGH University of Krakow, Poland\\
\small \texttt{rohits@agh.edu.pl}
}

\begin{document}
\maketitle
\begin{abstract}
Benchmark generators are essential for evaluating optimization algorithms, yet establishing relationships between landscape characteristics, underlying problem mechanisms, and search behavior remains challenging. This paper introduces PHYBORA, a configurable physics-derived benchmark generator for continuous black-box optimization, comprising five energy families: elastic networks, sextic multiwell potentials, pinned lattices, disordered fields, and Landau-type transitions. PHYBORA integrates interpretable physical controls, known global optima, and smooth, volume-preserving coordinate transformations that preserve critical-point structure and uniform-sampling fitness distributions. We establish these mathematical properties and empirically characterize landscape diversity, optimizer behavior, and representation robustness. The generated problems reveal contrasting difficulty regimes, ranging from highly multimodal yet tractable landscapes to structurally challenging problems with limited target attainment, alongside algorithm-dependent responses to dimensionality, evaluation budgets, and target precision. Comparisons with BBOB, GNBG, and MA-BBOB contextualize these findings within established benchmarking frameworks. By independently controlling physical landscape mechanisms and mathematical representations, PHYBORA extends existing benchmarking capabilities beyond comparative performance assessment toward controlled investigations of the origins of optimization difficulty, algorithm--problem interactions, and representation sensitivity.%Comparisons with BBOB, GNBG, and MA-BBOB demonstrate complementary diagnostic capabilities. PHYBORA extends existing benchmarking capabilities by integrating physically interpretable landscape mechanisms with mathematically controlled coordinate representations, enabling systematic investigations of optimizer behavior and representation robustness.%Comparisons with BBOB, GNBG, and MA-BBOB reveal substantial overlap in optimizer-response patterns. PHYBORA complements established benchmarks by providing physically interpretable landscapes and mathematically controlled representations for investigating optimization behavior.
\end{abstract}


% ACM CCS categories are required by the GECCO submission instructions.

\section{Introduction}
Benchmark generators do more than supply objective functions for comparing optimization algorithms: they determine which problem characteristics can be varied, which quantities can be measured, and how confidently observed solver behavior can be interpreted. Standardized frameworks such as COCO/BBOB have made target-based and anytime evaluation reproducible~\cite{hansen2021coco,hansen2022anytime}, while configurable generators and landscape analysis support systematic investigations of conditioning, multimodality, interactions, and algorithm selection~\cite{yazdani2023gnbg,kerschke2016flacco,kerschke2019selection}. A complementary challenge is to construct families in which changes to the underlying landscape can be traced to explicit mechanisms, rather than understood only through numerical descriptors or aggregate difficulty scores.

Physical-energy models provide a useful starting point for such constructions. Restoring forces and spring couplings introduce identifiable coordinate interactions; periodic substrates create competing local basins; spatial heterogeneity perturbs a landscape locally; and symmetry-changing potentials alter the number and arrangement of wells. These mechanisms motivate controlled optimization problems without requiring a computationally expensive physical simulator. These physical mechanisms provide a mathematical foundation for generating reproducible black-box landscapes with interpretable source parameters and controllable structural properties.

We introduce \PH{} (PHYsics-derived Benchmark for Optimization Regime Analysis), a configurable generator built from five energy families. Every admissible source is defined on a fixed box and has an analytically known zero-valued global optimum. Two additional operations distinguish the source landscape from its coordinate description. A smooth placement map moves a known minimizer to a specified interior location, while compactly supported, volume-preserving transformations create nonlinear representations of the \emph{same} source. Changing a physical coefficient can therefore be studied separately from changing coordinates: the latter preserves objective values, interior stationary-point structure, and the fitness distribution induced by uniform sampling of the feasible box.

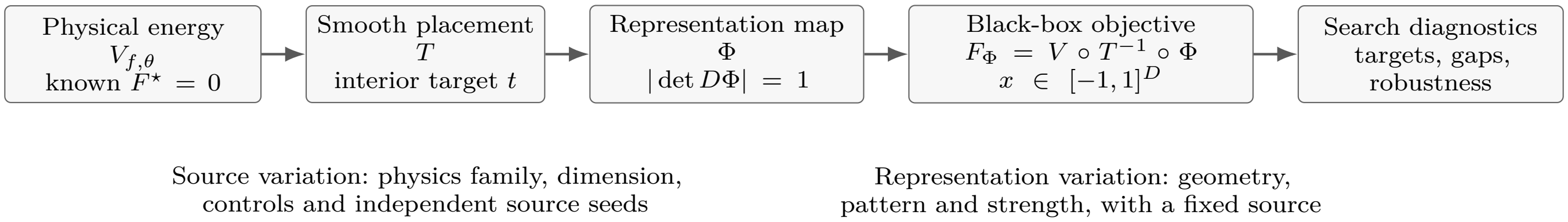
\begin{figure*}[!t]
\centering
\resizebox{\linewidth}{!}{%
\begin{tikzpicture}[font=\footnotesize,>=Latex, node distance=6mm and 5mm,
  core/.style={draw=black!60,rounded corners=2pt,align=center,minimum height=11mm,inner sep=3pt,fill=black!3},
  arrow/.style={-Latex,thick,draw=black!65}]
\node[core,text width=27mm] (src) {Physical energy\\$V_{f,\theta}$\\known $F^\star=0$};
\node[core,text width=25mm,right=of src] (place) {Smooth placement\\$T$\\interior target $t$};
\node[core,text width=29mm,right=of place] (repr) {Representation map\\$\Phi$\\$|\det D\Phi|=1$};
\node[core,text width=37mm,right=of repr] (obj) {Black-box objective\\$F_\Phi=V\circ T^{-1}\circ\Phi$\\$x\in[-1,1]^D$};
\node[core,text width=28mm,right=of obj] (diag) {Search diagnostics\\targets, gaps,\\robustness};
\draw[arrow] (src)--(place);
\draw[arrow] (place)--(repr);
\draw[arrow] (repr)--(obj);
\draw[arrow] (obj)--(diag);
\node[align=center,below=6mm of place,text width=67mm] {Source variation: physics family, dimension, controls and independent source seeds};
\node[align=center,below=6mm of obj,text width=68mm] {Representation variation: geometry, pattern and strength, with a fixed source};
\end{tikzpicture}%
}
\caption{PHYBORA separates physical-source variation from equivalent coordinate representations. Source changes and representation changes can be studied with a common black-box evaluation protocol.}\label{fig:pipeline}

\end{figure*}

Figure~\ref{fig:pipeline} illustrates the separation between physical-source construction, minimizer placement, and equivalent representations. We examine whether the resulting problems exhibit distinguishable finite-budget search regimes, whether familiar performance measures retain information when target attainment saturates, and how reference algorithms respond to matched changes of representation. The study covers 300 independently generated physical sources, 3,100 source--representation configurations, and 99,200 runs of four reference optimizers. This experimental design characterizes the diagnostic capabilities of PHYBORA across independently generated problem instances and configurable landscape representations.

The contributions are fourfold. First, we specify five nonnegative energy constructions with physically interpretable controls, known global optima, and, for selected families, exact stationary-point counts. Second, we combine these sources with exact minimizer placement and smooth, box-preserving, volume-preserving coordinate maps, making source variation and representation variation independently configurable. Third, we establish the relevant mathematical invariants and examine their numerical realization on generated instances. Fourth, we characterize finite-budget difficulty, algorithm--problem interactions, and coordinate robustness using source-resolved analyses, with a sampled comparison against BBOB, GNBG, and MA-BBOB to assess external complementarity. The resulting framework extends existing benchmarking capabilities through physically interpretable landscape mechanisms and mathematically controlled representation variation.

\section{Related Work and Positioning}
\subsection{Benchmark methodologies and generators}
Continuous black-box optimization already has well-developed benchmark functions, generators, and evaluation methodology. COCO/BBOB combines structured mathematical functions with reproducible instances, accuracy targets, and anytime comparisons~\cite{hansen2021coco,hansen2022anytime}. GNBG instead offers a configurable numerical construction in which landscape properties such as conditioning, modality, and component interactions can be varied~\cite{yazdani2023gnbg}; GNBG-III develops property-aware diagnostic evaluation~\cite{salgotra2026gnbgiii}. Tools such as IOHexperimenter, IOHanalyzer, and Nevergrad provide experimental interfaces or analysis environments rather than the same kind of physical-source construction~\cite{denobel2021ioh,wang2022iohanalyzer,rapin2020nevergrad}. These approaches address related but distinct stages of benchmark design and use.

Methods for constructing new test landscapes also include function composition, learned descriptors, and automated function discovery. MA-BBOB mixes and shifts existing BBOB functions~\cite{vermetten2025mabbob}; neural generators seek prescribed landscape characteristics~\cite{prager2023neural}; and evolutionary or language-model-based methods generate optimization tasks automatically~\cite{he2024evolving,achtelik2026eotf}. PHYBORA introduces a physics-derived approach to benchmark
generation in which source functions are explicit finite-dimensional energies assembled from identifiable potential and interaction terms. This makes their controls physically interpretable and permits analytic guarantees that can be examined independently of observed optimizer performance. Appendix~\ref{app:context} summarizes the roles of the comparison frameworks.

\subsection{Fitness-landscape diagnostics and representation}
Exploratory landscape analysis connects measured function properties with algorithm behavior and selection~\cite{kerschke2016flacco,vanstein2024explainable,kerschke2019selection,kerschke2019survey}. The effect of representation is likewise a longstanding issue: BBOB uses rotations and nonlinear transformations, and invariance properties have been studied for CMA-ES and PSO~\cite{finck2009bbob,hansen2011invariance,hansen2016cma}. PHYBORA advances representation-controlled benchmarking by integrating nonlinear, compactly supported, volume-preserving diffeomorphisms with a fixed feasible box and independently configurable physical sources. Its specific experimental construction combines a \emph{nonlinear, compactly supported, volume-preserving diffeomorphism} with a fixed box and a fixed physical source. Unlike an arbitrary rotation, the map takes the box onto itself; unlike a generic warp, it preserves the uniform-sampling fitness distribution. Consequently, any observed change in optimizer behavior is evaluated under known source, optimum, topology, and sampling-distribution controls. Whether a particular solver is sensitive to these representations remains an empirical question (Sec.~\ref{sec:empirical}).

\section{PHYBORA: Mathematical Generator Construction}\label{sec:generator}
\subsection{Generator objects, admissible domain, and source coordinates}
The basic object of PHYBORA is a generated black-box optimization problem, not an element of a fixed test-function list. Each instance combines a physical source with reproducibly chosen placement and representation controls. Its specification is
\begin{equation}\label{eq:identity}
\mathcal I=(f,D,\theta,\xi,\zeta,\gamma,\lambda),
\end{equation}
Here $f$ identifies the energy family, $D\geq2$ is the dimension, $\theta$ contains physical controls, $\xi$ identifies the stochastic source construction, $\zeta$ controls minimizer placement, and $(\gamma,\lambda)$ determine representation geometry and strength. All instances use the feasible box $\Om_D=[-1,1]^D$. Family energies are evaluated in scaled native coordinates,
\begin{equation}\label{eq:coordinates}
u_i(y)=\frac{y_i-c_i}{s_i},\qquad s_i>0,
\end{equation}
The centers $c_i$ and positive scales $s_i$ are generated with the source. They determine where the native physical energy is situated in the common box, before the independent placement and representation operations are applied. Admissibility requires that all analytically counted interior stationary points and the selected minimizer lie inside $\Om_D$. In the studied \emph{spread-center} design, $|c_i|\in[0.22,0.58]$ and $s_i\leq0.72$, with additional clearance checks; a centered mode is also supported. The energy definitions below use $u=u(y)$, and the corresponding coefficients and controls are specified by family.

\subsection{Five physical-energy families}\label{sec:families}
\begin{figure*}[!t]
\centering\includegraphics[width=\textwidth]{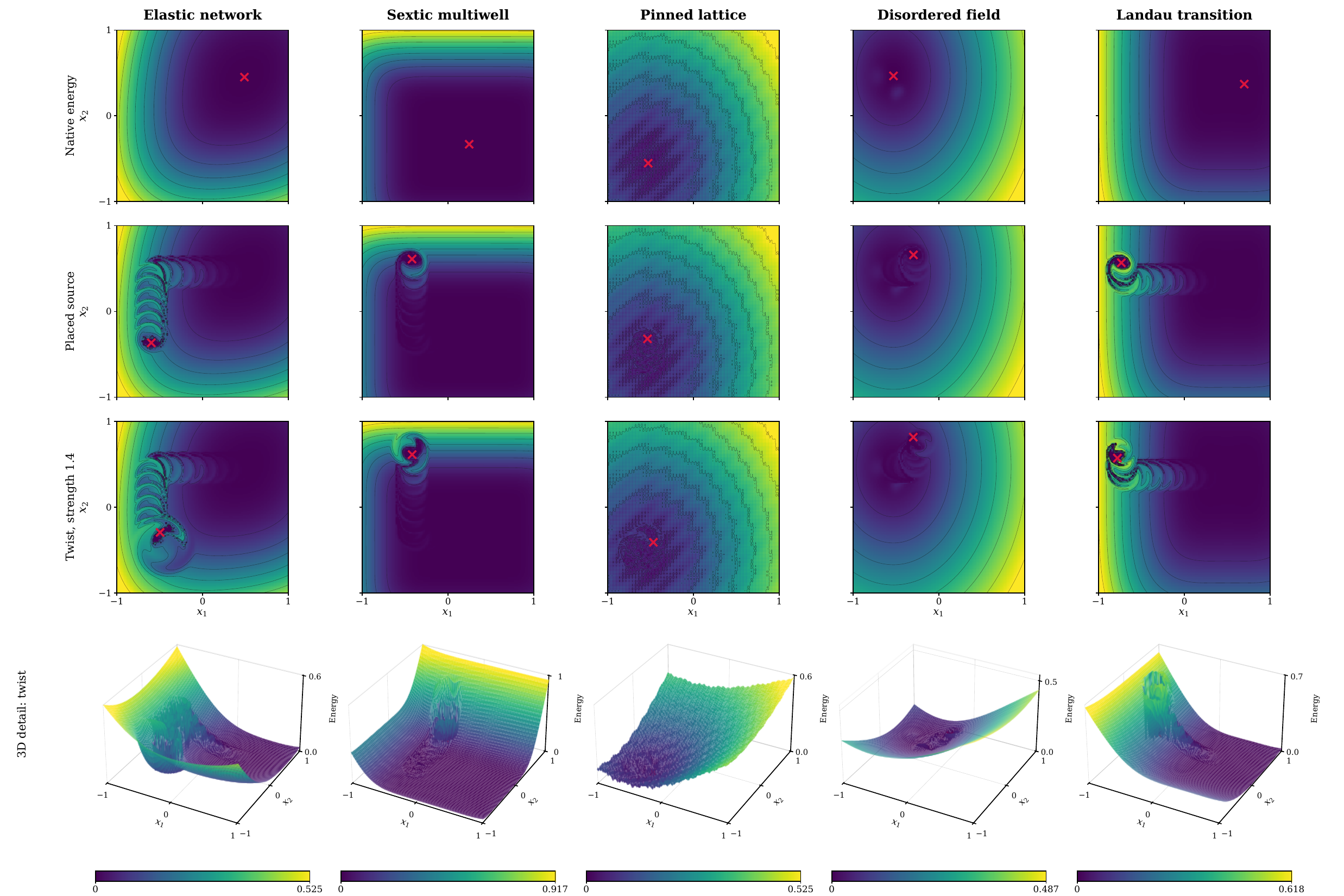}
\caption{Five mathematically defined energy families in $D=2$: native energy (top), its smooth minimizer placement (middle), and an equivalent strength-1.4 local representation twist (third row). The fourth row provides the corresponding 3-D twisted surface. Each column is based on the same physical source, with common \emph{within-column}, not cross-family, color limits for $\log_{10}(1+F/S)$ and one known global minimizer marked by a cross. Native stationary-point topology and objective values are unchanged by placement or equivalent representation, although their coordinate geometry changes.}
\label{fig:five-sources}

\end{figure*}

The five energy families draw on established concepts in mathematical physics: anharmonic interactions in nonlinear
spring lattices~\cite{dauxois2008fpu}, polynomial $\phi^6$ multiwell potentials~\cite{dorey2011phi6}, periodic substrate interactions in Frenkel--Kontorova systems~\cite{braun1998fk}, disorder and pinning in elastic media~\cite{giamarchi1994pinned}, and Landau order-parameter expansions for phase transitions~\cite{chaikin1995principles}. PHYBORA translates these physical mechanisms into configurable, finite-dimensional energy landscapes with analytically known global optima and explicit structural controls, enabling systematic investigations of their associated optimization regimes. Table~\ref{tab:source-controls} summarizes the parameter ranges and controls, while Fig.~\ref{fig:five-sources} illustrates the resulting landscapes and equivalent representations.

\subsubsection{Nonlinear elastic network}
Consider a graph $G=(\{1,\ldots,D\},\mathcal E)$ whose nodes represent scalar displacements and whose edges represent coupled springs. With positive anchoring coefficients $a_i,b_i$ and nonnegative coupling coefficients $k_{ij},q_{ij}$, define
\begin{equation}\label{eq:elastic}
\begin{aligned}
V_{\rm E}(y)&=\sum_{i=1}^{D}\left(a_iu_i^2+b_iu_i^4\right)\\
&\quad+\sum_{(i,j)\in\mathcal E}\left[k_{ij}(u_i-u_j)^2
+q_{ij}(u_i-u_j)^4\right].
\end{aligned}
\end{equation}
The graph consists of a ring with additional randomly generated chords; in $D=2$ the ring reduces to a single undirected edge. The on-site terms represent restoring energy relative to a reference configuration ($u=0$), while differences represent harmonic and quartic spring energy along edges; no physical boundary-value problem is solved. Quadratic and quartic terms penalize displacement, while the differences couple coordinates. Since $a_i>0$, the Hessian has a strictly positive quadratic anchor contribution; the remaining terms are convex. Consequently, $V_{\rm E}$ is strictly convex, with its only stationary point and global minimizer at $u=0$. Two controls rescale, respectively, the anchoring and quartic coefficients (\emph{stiffness}) and the edge coefficients (\emph{coupling}), providing an interpretable interaction mechanism without changing the known minimum.

\subsubsection{Separable sextic multiwell energy}
A polynomial energy with analytically countable stationary points is
\begin{equation}\label{eq:morse}
V_{\rm M}(y)=\sum_{i=1}^{D}w_i u_i^2
\left[(u_i^2-a^2)^2+\epsilon\right],
\end{equation}
where $w_i>0$, $a>0$, and $0<\epsilon<a^4/3$. The terminology \emph{sextic multiwell} distinguishes this polynomial construction from the exponential interatomic Morse potential. Each coordinate derivative factorizes as
\begin{equation}\label{eq:multiwell-derivative}
\frac{\partial V_{\rm M}}{\partial u_i}
=2w_i u_i\left[3u_i^4-4a^2u_i^2+a^4+\epsilon\right].
\end{equation}
Thus its stationary coordinates are $0$ and $\pm\sqrt{z_-}$, $\pm\sqrt{z_+}$, where
\begin{equation}\label{eq:zroots}
z_{\pm}=\frac{2a^2\pm\sqrt{a^4-3\epsilon}}{3}.
\end{equation}
The points $u_i=0,\pm\sqrt{z_+}$ are strict scalar local minima; $\pm\sqrt{z_-}$ are strict maxima. Under the domain-admissibility checks these give exactly $5^D$ interior stationary points, $3^D$ local minima, and $2^D$ local maxima, with the rest saddles. Because $\epsilon>0$, the only global minimizer is $u=0$, despite the exponentially many local minima. Stiffness scales the positive weights. The implemented barrier factor $\beta$ sets $\epsilon=0.025/\beta$ (not $0.025\beta$), subject to $0<\epsilon<a^4/3$; this increases the side-well barrier as $\beta$ increases. Realized scalar barrier heights for the studied recipes are reported in Appendix~\ref{app:physical}.

\subsubsection{Periodically pinned lattice}
To combine anchoring, periodic substrate pinning, and pair interactions, define
\begin{equation}\label{eq:pinned}
\begin{aligned}
V_{\rm P}(y)&=\sum_{i=1}^{D}\left[a_i u_i^2+b_i(1-\cos(2\pi\nu_i u_i))\right]\\
&\quad+\sum_{(i,j)\in\mathcal E}k_{ij}\left[1-\cos(2\pi(u_i-u_j))\right].
\end{aligned}
\end{equation}
Here $a_i>0$, $b_i,k_{ij}\geq0$ and $\nu_i\in\mathbb N$; the implemented interaction graph is the nearest-neighbor chain to reflect local lattice adjacency, in contrast to the elastic family's optional long-range chords. The integer frequency multiplier $q\in\{1,2,3\}$ acts on each sampled base frequency $\nu_i^{(0)}\in\{2,3,4\}$ as $\nu_i=q\nu_i^{(0)}$; frequencies are not redrawn after applying $q$. Frequency, barrier amplitude, coupling and anchor stiffness separately determine the scale and oscillatory structure of the energy. All terms are nonnegative, so the unique global minimum occurs at $u=0$ (equivalently, $y=c$), where $V_{\rm P}=0$. Frequency, barrier amplitude, and coupling jointly determine a parameter-dependent pattern of local oscillations and interacting basins. This family probes search in periodically structured landscapes with an exactly known optimum.

\subsubsection{Spatially disordered field}
A disordered energy combines quadratic anchoring with spatially localized Gaussian responses on coordinate pairs. For defect $\ell$, choose coordinates $(i_\ell,j_\ell)$, a center $(p_\ell,q_\ell)$, and width $\sigma_\ell>0$, defining
\begin{equation}\label{eq:defect}
 g_\ell(u)=\exp\!\left[-\frac{(u_{i_\ell}-p_\ell)^2+
 (u_{j_\ell}-q_\ell)^2}{2\sigma_\ell^2}\right].
\end{equation}
The source energy is
\begin{equation}\label{eq:disorder}
V_{\rm D}(y)=\sum_{i=1}^{D}a_i u_i^2
+\sum_{\ell=1}^{L}d_\ell\left[g_\ell(u)-g_\ell(0)\right]^2,
\end{equation}
where $a_i>0$ and $d_\ell\geq0$. Subtracting $g_\ell(0)$ inside each square ensures that the defects remain compatible with the known global minimizer. In the generator, a defect fraction selects $L=\max\{1,\allowbreak\lceil\rho\max(4,\allowbreak 2D)\rceil\}$ defects from a reproducible candidate list, while a strength factor scales their amplitudes. The squared defect responses have zero value and zero first derivative at $u=0$; positive quadratic anchors make this point a strict local minimum and the unique global zero. Thus defect heterogeneity is added without displacing the optimum.

\subsubsection{Landau-type transition energy}
For $w_i>0$, define the separable quartic energy
\begin{equation}\label{eq:landau}
V_{\rm L}(y)=\sum_{i=1}^{D}w_i\left(
 \frac{u_i^4}{4}-\frac{\mu_i u_i^2}{2}
 +\frac{[\mu_i]_+^2}{4}\right),
\end{equation}
where $[z]_+=\max(z,0)$. For $\mu_i>0$, the term is $w_i(u_i^2-\mu_i)^2/4$ and has two equal global wells at $\pm\sqrt{\mu_i}$. For $\mu_i<0$, its unique minimizer is zero; $\mu_i=0$ would be a degenerate transition and is excluded from the tested three-regime design. If $k=\#\{i:\mu_i>0\}$, then
\begin{equation}\label{eq:landau-counts}
N_{\rm global}=2^k,\qquad N_{\rm crit}=3^k
\quad (\mu_i\ne0\ \forall i).
\end{equation}
The \emph{single}, \emph{mixed}, and \emph{split} regimes set $k=0$, $k=\lceil D/2\rceil$, and $k=D$. Changing the discrete Landau regime creates a \emph{new physical source} even when the numeric seed label is retained; it is not an equivalent representation. The study measures attainment of the \emph{global optimum value}, not recovery of a designated minimizer, so the $2^k$ equal global wells are all acceptable. Multiplicity is one reason not to interpret a cross-family success ordering as an intrinsic scale of difficulty. A positive barrier control rescales $\mu_i$ as $\mu_i\leftarrow\mu_i\sqrt{\beta}$, subject to domain admissibility.

\begin{table*}[!t]
\caption{Five native families: baseline generator sampling and explicit structural controls. $U[a,b]$ denotes a uniform distribution; all random draws are deterministically seeded by family, dimension, source seed, and regime. The controls preserve the stated admissibility conditions but need not cause monotonic optimizer difficulty.}\label{tab:source-controls}
\centering\footnotesize\setlength{\tabcolsep}{4pt}
\begin{tabularx}{\textwidth}{@{}lXXl@{}}
\toprule
Family & Baseline parameterization & Exposed physical controls & Certified structure\\
\midrule
Elastic network & $a_i\sim U[.14,.40]$, $b_i\sim U[.04,.15]$; ring/chord edges with positive quadratic and quartic weights & Stiffness factor; coupling factor & Strict convexity, unique minimum\\
Sextic multiwell & $a\sim U[.62,.68]$, $\epsilon=.025$, $w_i\sim U[.6,1.4]$ & Stiffness factor; barrier factor through $\epsilon$ & $5^D$ interior critical points; $3^D$ local minima\\
Pinned lattice & $a_i\sim U[.03,.12]$, $b_i\sim U[.03,.16]$, base $\nu_i\in\{2,3,4\}$; chain coupling & Stiffness; barrier; coupling; frequency multiplier & Unique zero optimum; variable oscillation\\
Disordered field & $a_i\sim U[.10,.25]$; $\max(4,2D)$ candidate Gaussian defects; widths $U[.16,.32]$ & Stiffness; defect fraction; defect strength & Unique zero optimum; spatial defects\\
Landau transition & $w_i\sim U[.6,1.4]$; tested $\mu_i=\pm .36$ & Regime (single/mixed/split); stiffness; barrier & $2^k$ global minima; $3^k$ critical points\\
\bottomrule
\end{tabularx}
\end{table*}

\subsection{Minimizer placement and equivalent representations}\label{sec:transform}
Changing a source parameter and changing its coordinates have different mathematical consequences. To control the latter independently, PHYBORA first relocates a known native minimizer $a$ to a reproducibly chosen interior target $t=t(\zeta)$. The placement map $T$ satisfies $T(a)=t$ and is built from finitely many exact, compactly supported half-turns in coordinate planes. Each displacement is divided into feasible hops, with a smooth radial half-turn about the hop midpoint transporting the current position. This construction is invertible, has unit determinant, and fixes a neighborhood of the box boundary. A plain translation would generally leave the fixed feasible box; an arbitrarily truncated translation would not generally preserve volume. The half-turn construction avoids both problems without numerically integrating a transport differential equation.

An elementary representation twist acts on coordinate pair $(i,j)$ around a safe center $m$. In polar coordinates $(r,\varphi)$ about $m$ it is
\begin{equation}\label{eq:twist}
H_{ij}(r,\varphi)=(r,\varphi+\alpha(r)),
\end{equation}
with $\alpha(r)=\lambda h((r-r_{\rm in})/(r_{\rm out}-r_{\rm in}))$ for $r_{\rm in}<r<r_{\rm out}$, zero otherwise, and
\begin{equation}\label{eq:smoothstep}
h(s)=\exp\left(4-\frac{1}{s(1-s)}\right),\quad 0<s<1.
\end{equation}
The $C^\infty$ profile vanishes to all orders at the annulus boundaries and has unit peak value. Because its support is strictly inside $\Om_D$, the twist and its inverse are identical to the identity near the feasible boundary. A placement step uses a related smooth plateau profile whose angle equals $\pi$ around the transported point and tapers to zero outside its compact support. Negating the angle provides the exact inverse in either case.

A representation map $\Phi$ composes one or more twists. The \emph{local} pattern affects one coordinate pair, the \emph{disjoint} pattern uses nonoverlapping pairs, and the \emph{overlap} pattern chains successive pairs; an identity representation is also available. The tested nonlinear strengths are $\lambda\in\{0.8,1.4\}$ for matched geometries, with only the local pattern in two dimensions. A represented objective is obtained by composing the native energy with inverse placement and representation maps,
\begin{equation}\label{eq:placed}
F_{f,\theta,\Phi}(x)=V_{f,\theta}\!\left(T^{-1}(\Phi(x))\right),\qquad x\in\Om_D.
\end{equation}
A known global minimizer is $x^\star_\Phi=\Phi^{-1}(t)$, and any additional Landau global minima are transported by the same bijection. Thus a source-matched representation changes coordinate geometry without changing the optimization domain, optimum value, or underlying critical-point structure. The transformation can nevertheless alter the search trajectory of a coordinate-dependent optimizer; mathematical equivalence of functions under a bijection is not a claim of empirical solver invariance.

\begin{proposition}[Source optimum and selected topology]\label{prop:source}
For every admissible source specified in Sec.~\ref{sec:families}, $V\ge0$ and $\min_{\Om_D}V=0$. Elastic, sextic-multiwell, pinned-lattice, and disordered-field sources have one global minimizer. The Landau source has $2^k$ global minimizers, with $k$ as in~\eqref{eq:landau-counts}. Under the stated interior and nondegeneracy assumptions, elastic energy has one stationary point and the sextic multiwell has $5^D$ interior stationary points, of which $3^D$ are local minima.
\end{proposition}
\begin{proof}
All terms in~\eqref{eq:elastic}--\eqref{eq:disorder} are nonnegative and vanish at the native center. Strictly positive anchoring, or the positive sextic term $\epsilon w_i u_i^2$, makes this zero unique. The Landau terms are completed squares when $\mu_i>0$ and nonnegative single-well quartics when $\mu_i<0$, establishing the $2^k$ count. The derivative factorization in~\eqref{eq:multiwell-derivative} and discriminant in~\eqref{eq:zroots} give five distinct scalar critical points and three scalar minima; separability yields the claimed powers. Strict convexity of~\eqref{eq:elastic} follows from positive anchors and nonnegative convex coupling terms. Admissibility places all counted points inside the box.
\end{proof}

\begin{proposition}[Equivalence and measure preservation]\label{prop:flow}
For a fixed physical source, all admitted $T$ and $\Phi$ constructed as above are smooth, invertible, volume-preserving diffeomorphisms of $\Om_D$. Hence the representations in~\eqref{eq:placed} preserve the global optimum value, all interior stationary points up to a bijection, their objective values and Morse indices, and the distribution of objective values under uniform sampling of the box.
\end{proposition}
\begin{proof}
In polar coordinates the derivative of a pair twist is triangular, with diagonal entries one and thus determinant one. Its inverse is the negative-angle twist, and compact support ensures smooth identity matching at the box boundary. Finite compositions preserve invertibility and determinant one, even when coordinate pairs overlap. With $\Psi=T^{-1}\circ\Phi$, the chain rule gives $\nabla(V\circ\Psi)=D\Psi^\top\nabla V$, so critical points correspond bijectively. At a critical point the Hessians are congruent, yielding equal inertia, and objective values are unchanged. Finally, the change-of-variables theorem and $|\det D\Psi|=1$ imply $\Psi(X)\sim U(\Om_D)$ for $X\sim U(\Om_D)$, establishing the fitness-distribution claim.
\end{proof}

\begin{corollary}[Random-search distributional control]\label{cor:random}
Uniform independent random search has the same distribution of best-of-$B$ objective values on all representations of a fixed source, at every fixed budget $B$. Individual random-search trajectories can nevertheless differ across representations, including under paired seeds.
\end{corollary}

\subsection{Physical controls, instance identity, and generation workflow}\label{sec:controls}
Physical and representation controls answer different benchmarking questions. Stiffness, interaction coupling, barrier amplitude, substrate frequency, defect abundance and strength, and the Landau well regime modify the native energy $V_{f,\theta}$ and create new source landscapes. In contrast, the representation map $\Phi$ changes the coordinate description of a \emph{fixed} source. The latter is particularly useful when one wishes to study how much of a solver's behavior depends on representation rather than on a different distribution of objective values.

\begin{table*}[!t]
\caption{Predefined source-control recipes used in the experiments. Numbers are multiplicative factors for the controls named in the second column, except the integer periodic frequency multiplier and discrete Landau regime. Different physical seeds were used for the three recipe levels.}\label{tab:recipes}
\centering\footnotesize\setlength{\tabcolsep}{4.5pt}
\begin{tabularx}{\textwidth}{@{}lXlll@{}}
\toprule
Source family & Controlled quantities (in listed order) & Low & Mid & High\\
\midrule
Elastic network & Stiffness, coupling & $(0.5,0.3)$ & $(1.0,1.0)$ & $(2.0,2.0)$\\
Sextic multiwell & Stiffness, barrier & $(0.8,0.7)$ & $(1.0,1.0)$ & $(1.2,1.8)$\\
Pinned lattice & Barrier, coupling, frequency multiplier & $(0.7,0.4,1)$ & $(1.0,1.0,2)$ & $(1.8,2.0,3)$\\
Disordered field & Defect fraction, defect strength & $(0.25,0.3)$ & $(0.60,1.0)$ & $(1.0,2.5)$\\
Landau transition & Discrete well regime, fixed barrier factor $1$ & Single & Mixed & Split\\
\bottomrule
\end{tabularx}
\end{table*}

\begin{figure}[h]
\centering\includegraphics[width=0.48\textwidth]{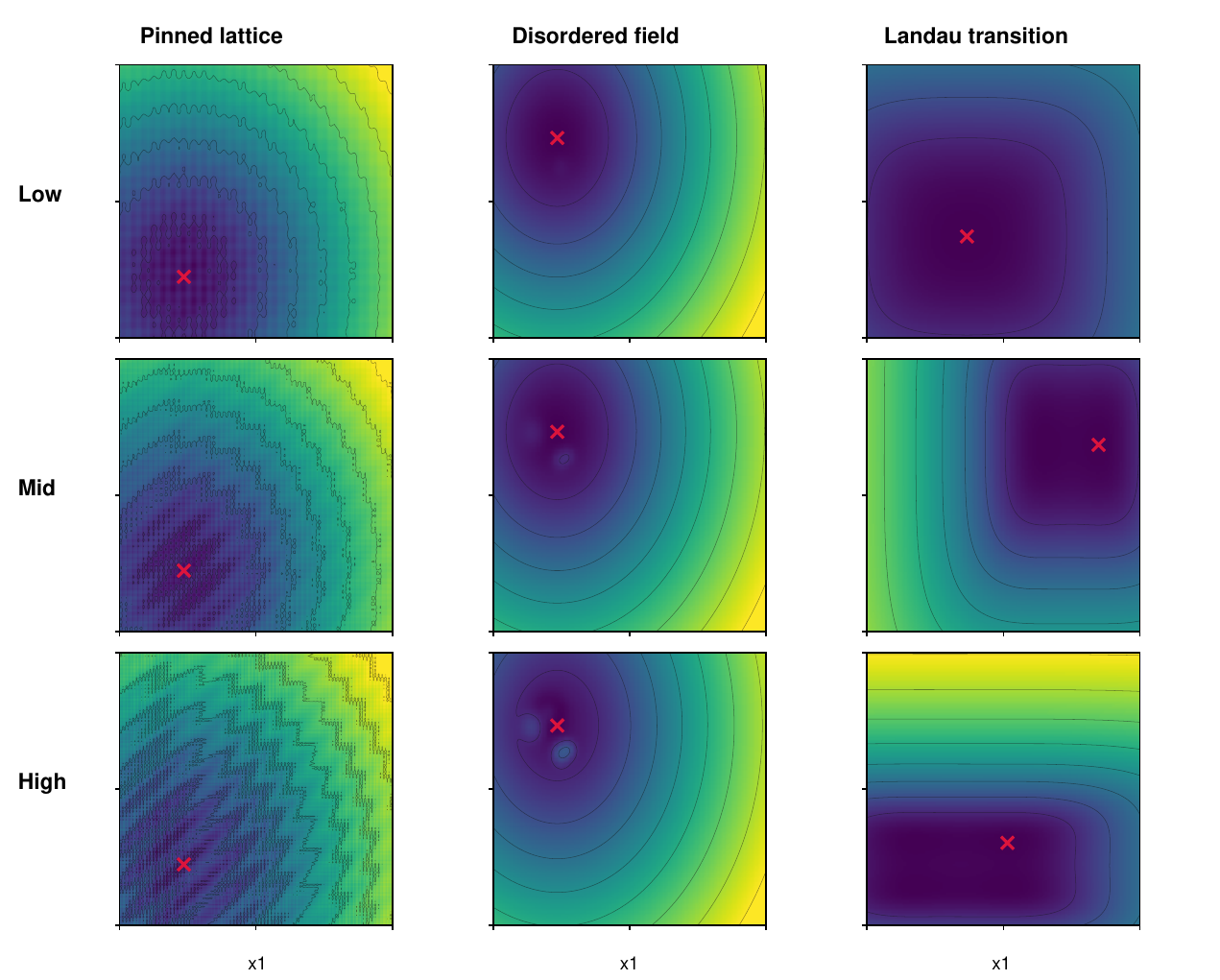}
\caption{Selected low, mid, and high physical-control regimes in $D=2$ for the pinned lattice, spatially disordered field, and Landau transition. These are native source energies before placement and representation transformations; color scales are comparable within, not across, families. The complete five-family gallery is in Appendix~\ref{app:physical-controls}.}
\label{fig:five-controls}

\end{figure}

The low, mid, and high recipes specify reproducible combinations of physical controls, not assumed universal levels of optimization hardness. Figure~\ref{fig:five-controls} illustrates three representative source changes; Appendix~\ref{app:physical-controls} provides all five families. Algorithm~\ref{alg:phybora-generation} shows how one instance is built. The source energy is generated first, an analytic global minimizer is identified, and independent placement and representation maps are constructed. The procedure does not solve an optimization problem in order to locate its optimum. Admissibility is checked rather than enforced by silently altering the requested coefficients. A successful instance supplies an objective, its feasible domain, a known optimum and minimizer, and a reproducible specification of the source and maps.

\begin{algorithm}[!t]
\caption{Generation of one PHYBORA benchmark instance}\label{alg:phybora-generation}
\footnotesize
\begin{algorithmic}[1]
\Require Family $f$, dimension $D\geq 2$, controls $\theta$, regime $r$; source, placement and geometry seeds $(\xi,\zeta,\gamma)$; representation pattern $p$ and strength $\lambda$
\Ensure Objective $F_\Phi$, domain $\Omega_D$, known optimum $F^\star$, known minimizer $x^\star_\Phi$, manifest $\mathcal{M}$
\State $V\gets\Call{BuildSource}{f,D,\theta,r,\xi}$
\State $a\gets\Call{KnownMinimizer}{V}$
\State $t\gets\Call{DeterministicTarget}{D,\zeta}$
\State $T\gets\Call{SmoothTransport}{a,t,\zeta}$
\State $\Phi\gets\Call{Representation}{D,\gamma,p,\lambda,t}$
\If{a parameter, domain, or mapping contract fails}
  \State \Return inadmissible configuration
\EndIf
\State $F_\Phi(x)\gets V(T^{-1}(\Phi(x)))$, for $x\in\Omega_D$
\State $x^\star_\Phi\gets\Phi^{-1}(t)$; $F^\star\gets 0$
\State $\mathcal{M}\gets\Call{CanonicalManifest}{V,T,\Phi,x^\star_\Phi}$
\State \Return $(F_\Phi,\Omega_D,F^\star,x^\star_\Phi,\mathcal{M})$
\end{algorithmic}
\end{algorithm}
%\appendix

%\noindent\textit{Illustrative use.}\enspace
For a physical-regime experiment, a researcher varies $\theta$ or the Landau regime while drawing new physical sources. For a representation-robustness experiment, the researcher instead fixes $(f,D,\theta,r,\xi,\zeta)$ and compares identity with one or more nonidentity maps under the same solver budgets. For example, an admissible ten-dimensional disordered-field source may be evaluated with identity coordinates and a local twist of strength $1.4$. Both cases have the same known optimum value and mathematically corresponding minimizers, so a change in solver performance can be investigated without changing the native energy. Section~\ref{app:reproduction} describes practical instance construction. Repeated stochastic optimizer trials are measurements on these instances, not additional generated physical sources.

\section{Experimental Methodology}
\subsection{Source and representation design}
To examine both structural variation and algorithm response, we generated sources from all five families in dimensions $D\in\{2,5,10\}$. Twenty independent source configurations per family--dimension cell gave 300 physical sources, of which 180 formed a design population and 120 a separately sampled held-out population. The assignment (12 and eight source labels per cell, respectively) preceded the performance analysis. This split checks whether descriptive patterns recur in another sampled population; it is not presented as out-of-distribution prediction. Every two-dimensional source was evaluated in five coordinate representations, and every five- or ten-dimensional source in 13, giving $100\times5+200\times13=3{,}100$ configurations. These include identity and matched local, disjoint, or overlapping twists at the designated strengths. Three joint physical-control recipes were distributed across source seeds. Throughout, the physical source is the statistical replication unit; representation conditions and optimizer repetitions are repeated measurements on that source.

Because the five energy families have different numerical scales, target quality is expressed relative to a source-specific reference $S=\max\{10^{-8},Q_{0.8}-Q_{0.2}\}$. The quantiles are estimated from 256 reproducibly seeded uniform samples of each native-source objective. The resulting $S$ remains unchanged across its equivalent representations, so coordinate effects are not confounded by changes in the normalization denominator. Normalization supports comparisons of attained \emph{relative} quality; it does not make different families intrinsically equally difficult.

Four distinct search strategies provide a diagnostic panel: uniform random search, a single-parent adaptive-mutation evolution strategy (ES), differential evolution (DE)~\cite{storn1997de}, and covariance matrix adaptation evolution strategy (CMA-ES)~\cite{hansen2016cma}. Each source--representation--algorithm condition was run eight times with algorithm-specific seeds paired across representations of the same source. The budget $B=200D$ establishes a common finite-horizon comparison, not a claim of convergence. The primary target is $\tau=0.01S$, and additional checkpoints at $20D$, $50D$, $100D$, and $200D$ describe progress. Reaching the target was recorded but did not, by itself, stop a run; more than $99.97\%$ of design and $99.98\%$ of held-out trials consumed the nominal budget. The experiment contains 99,200 optimizer runs, including the few trials that terminated early under solver-specific criteria. Appendix~\ref{app:audit} specifies the reference implementations and the interpretation of the resulting checkpoints.

\begin{table}[!t]
\caption{Experimental scope and replication units. Each optimizer repetition is a stochastic realization, not a new generated source.}\label{tab:protocol}
\centering\footnotesize\setlength{\tabcolsep}{0.7pt}
\begin{tabular}{@{}ll@{}}\toprule
Quantity & Recorded design\\\midrule
Physical-source families & 5\\
Dimensions & $D\in\{2,5,10\}$\\
Sources & 180 design; 120 held-out\\
Representations & 3,100 total; including 300 identity\\
Optimization algorithms & Random, ES, DE, CMA-ES\\
Repeats per condition & 8; matched within source\\
Total optimization outcomes & 59,520 design; 39,680 held-out\\
Evaluation budget & $B=200D$\\
Primary target & $0.01S$; optimum value $0$\\
Statistical replication unit & Physical source, not individual run\\\bottomrule
\end{tabular}
\end{table}

\subsection{Performance indicators and statistical comparisons}
The generator has known minimum $F^\star=0$. Let $b_r$ denote the best observed objective value for a run. We analyze
\begin{equation}\label{eq:metric}
\begin{aligned}
g_r&=\frac{\max(b_r,0)}{S},\quad z_r=\log_{10}(1+g_r),\\
h_r(\tau)&=\indic\{b_r\le\tau\}.
\end{aligned}
\end{equation}
The indicator $h_r(\tau)$ records whether a run reaches the specified target, while the normalized gap $g_r$ and its compressed transform $z_r$ retain continuous solution-quality information even when binary success is uniformly high or low. We examine terminal attainment at normalized thresholds $10^{-4},10^{-3},10^{-2},10^{-1}$ and report incumbent quality at saved evaluation checkpoints. These checkpoint observations are not interpolated into unobserved evaluation-time-to-target curves.

Representation effects are evaluated as paired contrasts within a physical source. For source $s$, algorithm $a$, representation $\phi$, and repetition $r$, let $\delta_{s,a,\phi,r}=z_{s,a,\phi,r}-z_{s,a,I,r}$, where $I$ denotes identity. We average repeated contrasts over the eight runs and evaluated nonidentity representations within each source--algorithm condition, then compute percentile bootstrap intervals by resampling physical-source means. For the two exploratory algorithm comparisons in Sec.~\ref{sec:sourcepaired}, we first average each algorithm's eight runs within source and bootstrap the resulting paired source differences separately over 12 design or eight held-out sources, using 20,000 resamples. This prevents repetitions and coordinate representations from being treated as independent experimental units. The intervals describe uncertainty conditional on the sampled source populations; they are not prespecified confirmatory tests. Distinct random streams are created by hashing family, dimension, and source-seed labels, and sensitivity to grouping by repeated numeric seed labels is considered separately.

\subsection{Numerical qualification}
The mathematical guarantees concern admissible instances, whereas a software implementation must also realize the prescribed maps numerically. We therefore checked each generated configuration at a constructed global minimizer and assessed inverse-map consistency, equality of objective values under the prescribed source--representation correspondence, and numerical deviation of the Jacobian determinant from one. The complete predefined design of 3,100 configurations was subject to these checks. Section~\ref{sec:empirical} reports the observed discrepancies; the analytical arguments are given in the propositions and Appendix~\ref{app:transformation}.

\section{Empirical Results}\label{sec:empirical}
The empirical analysis addresses three linked questions. First, does the generator numerically realize the properties established by its mathematical construction? Second, do its physically distinct sources yield informative patterns of finite-budget difficulty across dimensions, targets, and reference optimizers? Third, how do equivalent representations and comparisons with established benchmarks characterize the diagnostic capabilities and distinctive experimental controls of
PHYBORA? The results are organized around these questions so that numerical validation, optimizer diagnostics, and external positioning remain distinct forms of evidence.

\subsection{Numerical validation of the generator}
Before interpreting search outcomes, we examine whether the generated test functions retain the defining mathematical properties under numerical evaluation. For each configuration, objective values were evaluated at an analytic minimizer, the representation maps were inverted, corresponding source and represented objective values were compared, and finite-difference Jacobian determinants were checked. These are implementation-level tests of a mathematically specified construction, not substitutes for the proofs in Sec.~\ref{sec:generator}.

Every one of the 3,100 tested configurations satisfied the predefined checks. The largest error in objective value at a known minimizer was $6.50\times10^{-17}$; inverse reconstruction and finite-difference Jacobian-determinant errors were at most $1.55\times10^{-15}$ and $2.68\times10^{-9}$, respectively. Objective values agreed exactly at the tested source--representation correspondences, and the instance specifications were reproduced deterministically (Table~\ref{tab:qualification}). These results establish the numerical consistency of PHYBORA across all 3,100 admissible configurations and demonstrate accurate realization of the prescribed mathematical constructions. Family-resolved results are provided in Appendix~\ref{app:audit}.

\begin{table}[!t]
\caption{Maximum numerical validation errors over all 3,100 generated representations.}\label{tab:qualification}
\centering\footnotesize
\begin{tabular}{@{}lr@{}}\toprule
Validation criterion & Maximum observed error\\\midrule
Objective at known minimizer & $6.50\times10^{-17}$\\
Inverse-map reconstruction & $1.55\times10^{-15}$\\
Source-matched objective equality & $0$\\
Finite-difference Jacobian determinant & $2.68\times10^{-9}$\\\bottomrule
\end{tabular}
\end{table}

\subsection{Difficulty regimes across source populations}
We next ask whether physical source mechanisms lead to distinguishable optimization regimes under the common $200D$ budget. Table~\ref{tab:regime} compares identity-representation target attainment across separately sampled design and held-out populations. The ordering is consistent across the two populations: sextic multiwell sources are solved to the primary target in every observed run, whereas pinned lattices rarely reach it; elastic and Landau sources are generally accessible, and disordered fields occupy an intermediate range. The result is not a universal ordering of function hardness, but a reproducible contrast for the chosen target, budgets, and solver panel.

\begin{table}[!t]
\caption{Identity-representation difficulty under the predefined target.}\label{tab:regime}
\centering\footnotesize\setlength{\tabcolsep}{1.4pt}
\begin{tabular}{@{}lrrr@{}}
\toprule
Family & Design (\%) & Held-out (\%) & Held-out mean $g$\\
\midrule
Sextic multiwell & 100.00 & 100.00 & 0.000031\\
Landau transition & 97.31 & 98.83 & 0.000722\\
Elastic network & 92.19 & 93.36 & 0.002402\\
Disordered field & 53.99 & 53.65 & 0.034716\\
Pinned lattice & 2.78 & 2.73 & 0.265729\\
\bottomrule
\end{tabular}
\end{table}

\begin{figure}[!t]
\centering\includegraphics[width=.99\columnwidth]{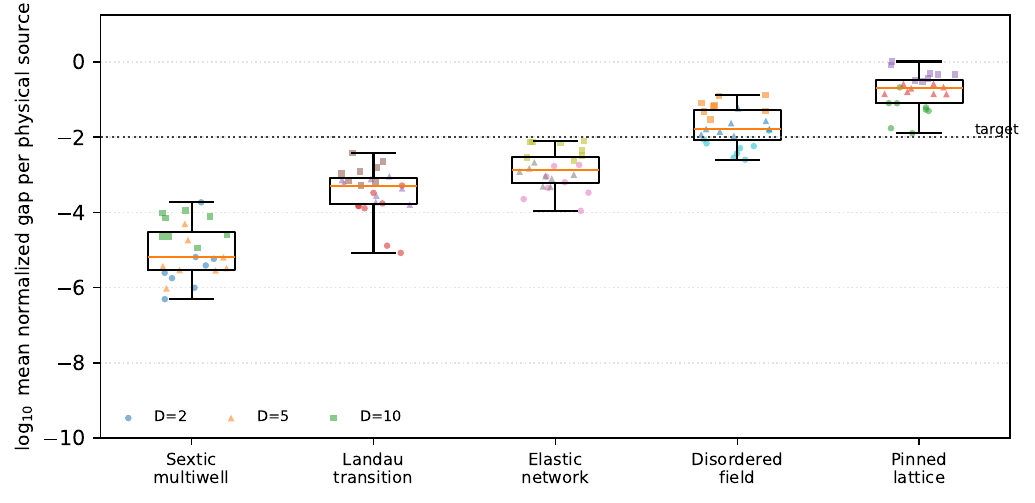}
\caption{Variation within held-out source families. Each point is the mean terminal normalized gap across four reference optimizers, each with eight runs, for one \emph{physical source} under the identity representation ($24$ sources per family). Boxplots summarize the distribution over sources, not over correlated optimizer repetitions; values are displayed on a logarithmic scale. The horizontal line marks the predefined target $g=10^{-2}$.}\label{fig:source-dist}

\end{figure}

\begin{figure}[!t]
\centering\includegraphics[width=.96\columnwidth]{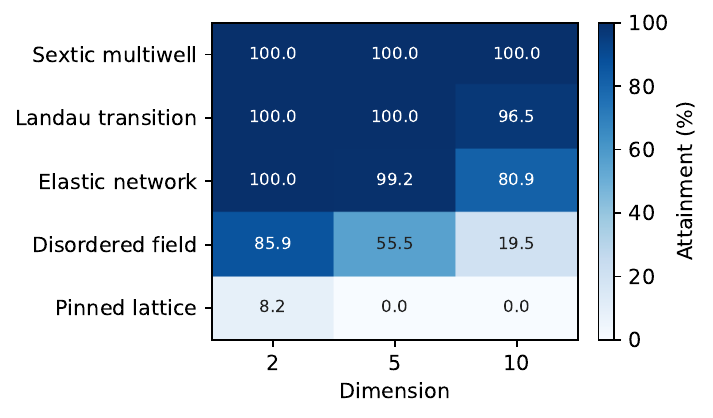}
\caption{Held-out identity target attainment by family and dimension, averaged descriptively over the four optimizers.}\label{fig:dim}

\end{figure}

These averages conceal important within-family and dimensional structure. Figure~\ref{fig:source-dist} resolves variation among physical sources, while Fig.~\ref{fig:dim} shows that the held-out disordered-field attainment falls from approximately $85.9\%$ in two dimensions to $55.5\%$ in five and $19.5\%$ in ten, even though the evaluation budget grows proportionally with dimension. The sextic family provides a complementary observation: despite having exactly $3^D$ local minima, it remains easy at the primary quality threshold throughout the tested dimensions. Hence the number of local minima alone is not a reliable proxy for finite-budget difficulty. On ten-dimensional pinned lattices the primary target is almost never met, making a binary success score insufficient for distinguishing solver outcomes.

\begin{figure}[!t]
\centering\includegraphics[width=\columnwidth]{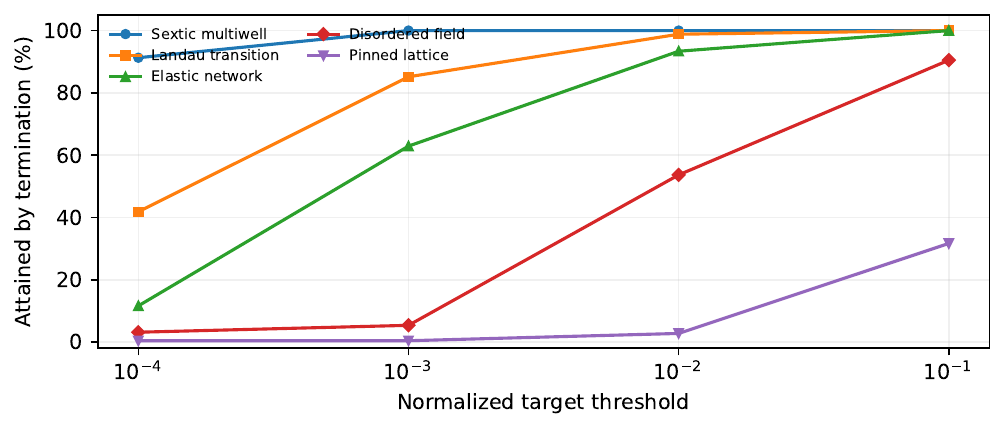}
\caption{Held-out terminal attainment versus normalized quality threshold for identity representations. Attainment is evaluated at recorded termination for each run.}\label{fig:target}

\end{figure}

Target precision changes the picture further (Fig.~\ref{fig:target} and Table~\ref{tab:ladder}). At the stricter normalized threshold $10^{-4}$, held-out attainment falls to approximately $91.3\%$ for sextic multiwell, $41.8\%$ for Landau, $11.6\%$ for elastic network, $3.1\%$ for disordered field, and $0.4\%$ for pinned lattice. Thus the same generated families support different levels of discrimination depending on the accuracy requirement. A single nominal success rate would obscure these differences and should not be treated as an intrinsic characterization of a source.

\begin{table}[!t]
\caption{Held-out identity terminal success (\%) at four normalized quality thresholds. Values quantify target dependence at the tested budget $200D$.}\label{tab:ladder}
\centering\footnotesize\setlength{\tabcolsep}{3.8pt}
\begin{tabular}{@{}lrrrr@{}}\toprule
Family & $10^{-1}$ & $10^{-2}$ & $10^{-3}$ & $10^{-4}$\\\midrule
Sextic multiwell & 100.0 & 100.0 & 100.0 & 91.3\\
Landau transition & 100.0 & 98.8 & 85.2 & 41.8\\
Elastic network & 100.0 & 93.4 & 62.9 & 11.6\\
Disordered field & 90.5 & 53.6 & 5.3 & 3.1\\
Pinned lattice & 31.6 & 2.7 & 0.4 & 0.4\\\bottomrule
\end{tabular}
\end{table}

\subsection{Algorithm-dependent failure modes}
A benchmark's diagnostic value also depends on whether it exposes differences among search mechanisms, rather than merely producing a range of average function difficulties. The ten-dimensional disordered field is illustrative: on held-out identity sources, CMA-ES reaches the primary target in $51.6\%$ of trials, compared with $10.9\%$ for DE, $15.6\%$ for ES, and $0\%$ for uniform random search. In two dimensions the corresponding rates lie between $82.8\%$ and $87.5\%$. This pronounced dimension--algorithm interaction is more informative than a family average because it identifies \emph{where} the tested search strategies begin to behave differently. It does not imply that one method is universally preferable on all disordered-field sources or at other budgets.

Pinned lattices reveal a different measurement limitation. All four reference optimizers miss the primary target on held-out ten-dimensional identity sources, yet their mean terminal $z$ scores are $0.1156$ (CMA-ES), $0.1634$ (DE), $0.1985$ (ES), and $0.2336$ (uniform random search). The target indicator is therefore saturated at zero while the continuous optimum-gap measure still separates the observed outcomes. Together with the disordered-field results, this shows why PHYBORA should be analyzed through dimension-resolved profiles and continuous quality measures rather than success rates alone.

\begin{table}[!t]
\caption{Two examples of algorithm--dimension interaction on held-out identity representations. Lower $z$ means better terminal quality.}
\label{tab:algorithmcases}
\centering\footnotesize\setlength{\tabcolsep}{3.6pt}
\begin{tabular}{@{}lrrr@{}}\toprule
Algorithm & \shortstack{Disordered\\2D hit (\%)} & \shortstack{Disordered\\10D hit (\%)} & \shortstack{Pinned 10D\\mean $z$}\\\midrule
CMA-ES & 82.8 & 51.6 & 0.1156\\
DE & 85.9 & 10.9 & 0.1634\\
ES & 87.5 & 15.6 & 0.1985\\
Random & 87.5 & 0.0 & 0.2336\\\bottomrule
\end{tabular}
\end{table}

\begin{figure*}[!t]
\centering\includegraphics[width=\textwidth]{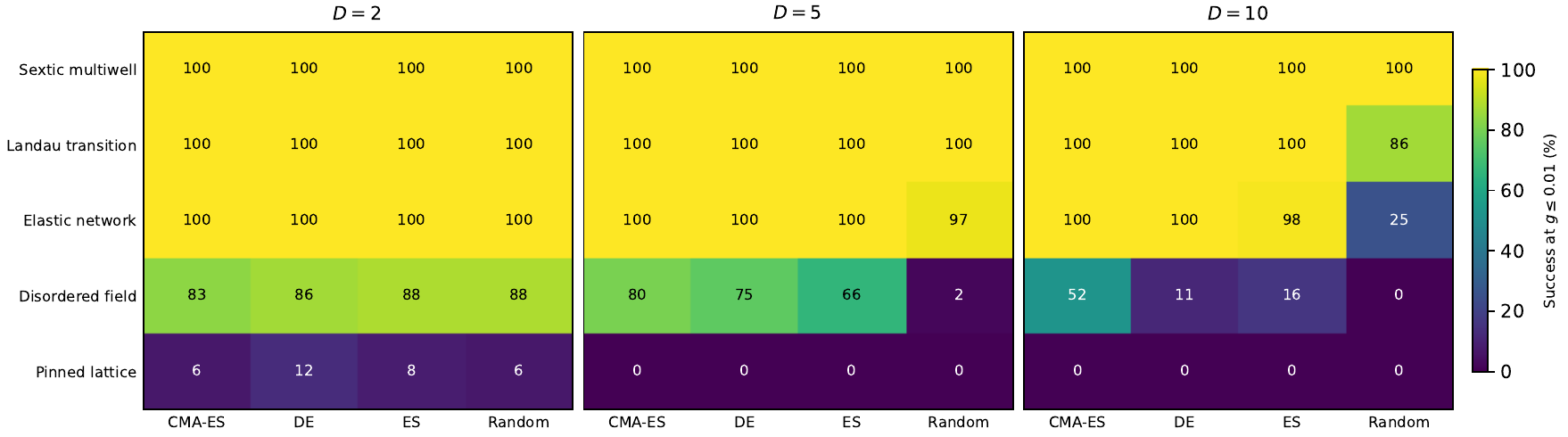}
\caption{Algorithm-resolved held-out identity-representation target attainment (\%), for all five source families at all tested dimensions. Each cell aggregates eight repetitions on eight held-out physical sources; darker values denote lower target attainment. The grid exposes family--dimension--algorithm interactions in the original-target attainment rates.}\label{fig:alg-grid}
\end{figure*}

\subsection{Source-paired statistical diagnostics}\label{sec:sourcepaired}
To examine whether these contrasts are consistent across independently generated sources, we compare algorithms \emph{within} each physical source before aggregating. Eight repetitions are averaged for each solver--source combination, and differences are then computed between solver means. Source-bootstrap intervals over the 12 design or eight held-out sources use 20,000 resamples (Table~\ref{tab:paired-diagnostics}). This analysis asks whether the apparent algorithm separations reflect more than a few unusually influential optimizer runs, while preserving the source as the unit of replication.

The source-paired CMA-ES minus DE target-attainment difference on ten-dimensional disordered fields is $+50.0$ percentage points in the design population and $+40.6$ in the held-out population. On ten-dimensional pinned lattices, where both compared methods have zero held-out target attainment, CMA-ES achieves lower terminal $z$ than uniform random search, with source-mean differences of $-0.1092$ and $-0.1179$ in the respective populations. The pinned-lattice differences are negative for every tested source in both splits. These contrasts illustrate two complementary diagnostic situations: separation in attainment when success is variable, and separation in solution quality when success is saturated. Because the contrasts were selected after examining the difficulty profiles, the intervals are exploratory rather than confirmatory evidence of prespecified effects.

\begin{table}[!t]
\caption{Exploratory source-paired contrasts in $D=10$: CMA-ES minus the comparator, mean [95\% source-bootstrap interval]. Positive success differences (percentage points, pp) and negative terminal-score differences favor CMA-ES.}
\label{tab:paired-diagnostics}
\centering\footnotesize\setlength{\tabcolsep}{3pt}
\begin{tabular}{@{}lr@{}}
\toprule
Comparison and source split & Difference [95\% CI] \\
\midrule
\multicolumn{2}{@{}l}{\emph{Disordered field: CMA-ES $-$ DE target success (pp)}} \\
\quad Design ($n=12$) & $+50.0$ $[+31.3,+66.7]$ \\
\quad Held-out ($n=8$) & $+40.6$ $[+17.2,+67.2]$ \\
\addlinespace[2pt]
\multicolumn{2}{@{}l}{\emph{Pinned lattice: CMA-ES $-$ Random terminal $z$}} \\
\quad Design ($n=12$) & $-0.1092$ $[-0.1230,-0.0972]$ \\
\quad Held-out ($n=8$) & $-0.1179$ $[-0.1280,-0.1099]$ \\
\bottomrule
\end{tabular}
\end{table}

\subsection{Budget-resolved progress on challenging families}
\begin{figure}[!t]
\centering\includegraphics[width=\columnwidth]{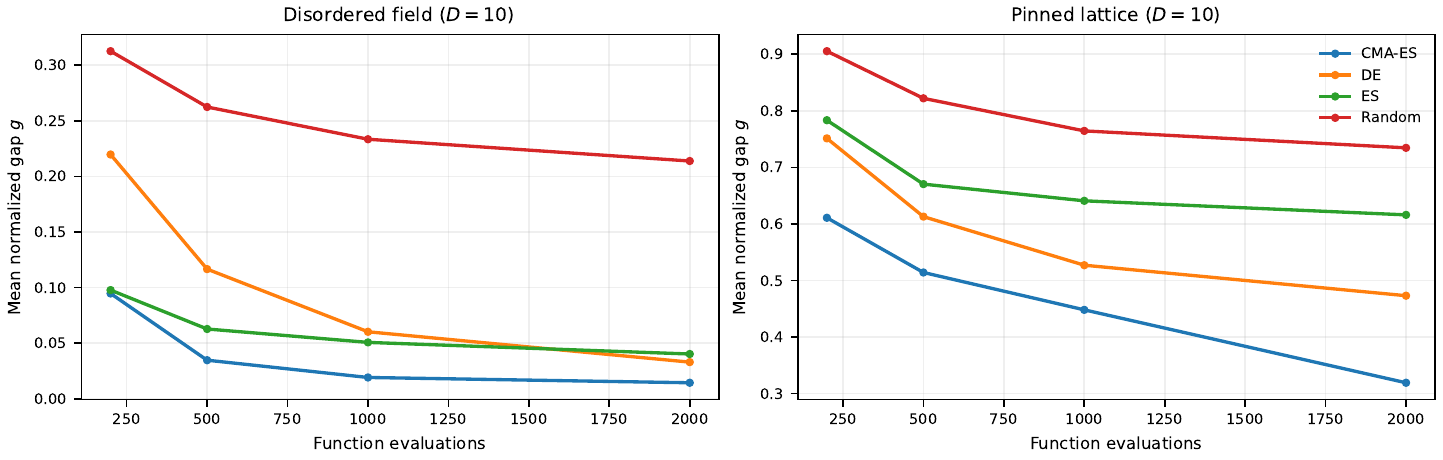}
\caption{Held-out identity-representation mean normalized gap at recorded checkpoints for 10-D disordered-field and pinned-lattice sources, where recorded coverage is complete. Each trajectory aggregates eight physical sources and eight solver repetitions per source.}\label{fig:anytime}

\end{figure}

Checkpoint trajectories show whether observed terminal differences are already present early in the search or emerge with additional evaluations. Figure~\ref{fig:anytime} compares two challenging ten-dimensional families at $20D$, $50D$, $100D$, and $200D$ evaluations, using only conditions with complete saved checkpoint coverage. On pinned lattices, CMA-ES reduces its mean normalized gap from $0.611$ to $0.319$, whereas uniform random search moves from $0.905$ to $0.735$. On disordered fields, the corresponding changes are $0.0947$ to $0.0144$ and $0.3126$ to $0.2138$. These are recorded incumbent-quality profiles rather than interpolated hitting-time curves. Their value is to expose the \emph{progress} underlying final rankings, especially in the pinned-lattice regime where the primary target remains unattained.

\subsection{Physical controls and observed difficulty}
The physical recipes connect observed difficulty with identifiable changes in the source construction. In disordered fields, target attainment decreases from $71.6\%$ under the low recipe to $38.5\%$ under the high recipe in design sources, with a similar change from $70.1\%$ to $38.0\%$ in held-out sources. On pinned lattices, the held-out mean normalized terminal gap increases from about $0.191$ to $0.420$ across the same nominal recipe levels. These recurring directions suggest useful \emph{regime-level} controls, rather than a universal monotonic hardness parameter. Several coefficients and the physical seeds change together across recipes, so the comparison cannot identify the causal contribution of an individual coefficient. The Landau regime, by contrast, controls a certified structural quantity directly: the number of equal global wells. \begin{table}[!t]
\caption{Identity-representation target success (\%) across the three physical-control recipes in both source populations. Recipe levels use distinct physical-source seeds.}\label{tab:recipe-results}
\centering\footnotesize\setlength{\tabcolsep}{3.3pt}
\begin{tabular}{@{}llrrr@{}}\toprule
Family & Split & Low & Mid & High\\\midrule
Elastic & Design & 91.4 & 93.5 & 91.7\\
 & Held-out & 94.1 & 94.1 & 91.1\\
Sextic & Design & 100.0 & 100.0 & 100.0\\
 & Held-out & 100.0 & 100.0 & 100.0\\
Pinned & Design & 4.4 & 3.4 & 0.5\\
 & Held-out & 1.7 & 5.2 & 0.5\\
Disordered & Design & 71.6 & 51.8 & 38.5\\
 & Held-out & 70.1 & 47.6 & 38.0\\
Landau & Design & 94.5 & 98.2 & 99.2\\
 & Held-out & 96.9 & 100.0 & 100.0\\\bottomrule
\end{tabular}
\end{table}

The representation strength has a more direct geometric interpretation because it can be changed while holding the source and transformation geometry fixed. At 1,400 matched source--pattern--seed geometries, increasing strength from $0.8$ to $1.4$ raised mean RMS coordinate displacement from $0.0331$ to $0.0567$ under identical probe points. Displacement increased in 1,398 cases and was unchanged in two cases where no probe point fell within an active region. This establishes that the strength parameter changes the coordinate map in the expected direction on the sampled geometries. It does not, by itself, imply any corresponding increase in optimization difficulty.

\subsection{Representation robustness and negative controls}
Equivalent representations provide a different experiment from varying physical-source parameters: the native objective, optimum, stationary-point structure, and uniform-sampling fitness distribution remain unchanged. We therefore compare transformed and identity coordinates \emph{within source}. Table~\ref{tab:effects} summarizes paired changes in $z$ after source-level aggregation. Across the four reference algorithms, the mean signed effects are small and every held-out 95\% source-bootstrap interval includes zero. Thus the pooled evidence does not establish a general performance penalty or advantage from the tested nonlinear twists. Family- and dimension-resolved magnitudes appear in Appendix~\ref{app:representation}; Table~\ref{tab:abs-effects} places them alongside baseline difficulty, since the largest raw changes occur on pinned-lattice sources that also have relatively large identity gaps.

Uniform random search gives these comparisons a particularly important negative control. For independent uniform queries, its \emph{distribution} of best-achieved objective values is exactly invariant to the permitted transformations (Corollary~\ref{cor:random}); paired runs using identical coordinates need not have identical outcomes. Nonzero absolute same-seed differences are therefore not sufficient evidence that the representation has introduced a genuinely harder objective. Interpreting coordinate sensitivity requires signed effects, source-level baselines, and the expected stochastic variability of the optimizer. The reported aggregate effects suggest limited systematic sensitivity in this particular solver panel and budget, not universal coordinate invariance.

\begin{table}[h]
\caption{Held-out absolute paired representation changes averaged over each source, optimizer, and tested alternative representation. Identity scores contextualize representation-change magnitudes across families; ratios describe aggregate magnitudes relative to the baseline.}\label{tab:abs-effects}
\centering\footnotesize\setlength{\tabcolsep}{3.7pt}
\begin{tabular}{@{}lrrr@{}}\toprule
Family & Mean $|\Delta z|$ & Identity $z$ & Ratio (\%)\\\midrule
Sextic multiwell & $0.0000012$ & $0.000013$ & $9.27$\\
Landau transition & $0.000025$ & $0.000313$ & $8.05$\\
Elastic network & $0.000082$ & $0.001035$ & $7.96$\\
Disordered field & $0.000957$ & $0.014062$ & $6.80$\\
Pinned lattice & $0.004663$ & $0.093507$ & $4.99$\\\bottomrule
\end{tabular}
\end{table}

\begin{table}[h]
\caption{Held-out mean paired representation effect on $z=\log_{10}(1+g)$; source bootstrap 95\% intervals. Positive means worse.}\label{tab:effects}
\centering\footnotesize\setlength{\tabcolsep}{4pt}
\begin{tabular}{@{}lrrr@{}}
\toprule
Algorithm & Mean & 95\% lower & 95\% upper\\
\midrule
CMA-ES & $-0.000326$ & $-0.000735$ & $0.000007$\\
DE & $0.000118$ & $-0.000226$ & $0.000462$\\
ES & $-0.000193$ & $-0.000774$ & $0.000349$\\
Random & $0.000161$ & $-0.000067$ & $0.000411$\\
\bottomrule
\end{tabular}
\end{table}

\begin{figure}[h]
\centering\includegraphics[width=\columnwidth]{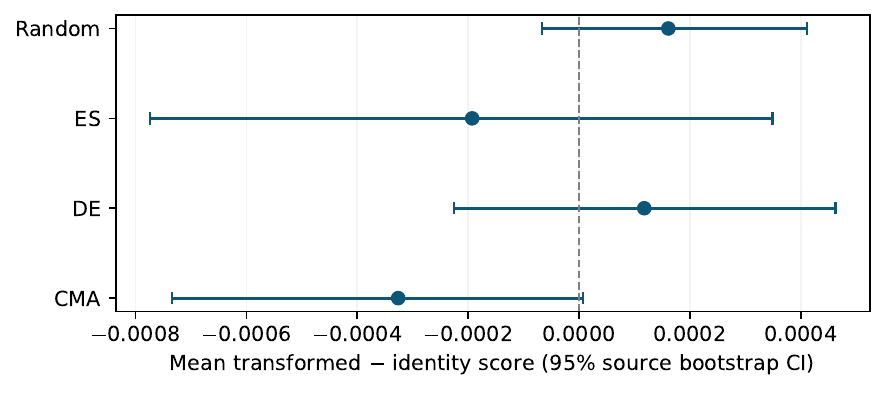}
\caption{Held-out source-level mean paired representation effect with 95\% source-bootstrap intervals; the dashed vertical line is zero.}\label{fig:repr}

\end{figure}

An alternative measure asks whether a representation reverses confidently distinguishable solver rankings on the same source. Under a practical-tie tolerance of $0.01$, four of 1,690 held-out eligible comparisons reverse ordering; with tolerance $0.03$, none of 1,041 comparisons do. The eligibility denominator changes because near-tied comparisons are excluded. These low observed reversal counts are consistent with the small pooled signed effects, while leaving open source-specific effects outside the tested tolerance and budget choices.

\subsection{Auxiliary information-accessibility analysis}
We also asked whether the tested information-accessibility descriptors can predict representation-induced performance changes across sources. The auxiliary analysis used 11,160 finite-budget observations and source-grouped evaluation. Adding these descriptors reduced source-weighted design cross-validation $R^2$ from $-0.0029$ for structural features alone to $-0.0522$, and the structural-only model obtained $-0.0215$ on held-out sources. These results indicate that the evaluated
information-accessibility descriptors provide limited predictive utility for representation-induced performance changes. This motivates further investigation of descriptors that capture optimizer-specific responses to controlled coordinate transformations. The protocol and negative findings are retained in Appendix~\ref{app:representation}.

\subsection{Comparative Diagnostic Analysis with Reference Benchmarks}
\label{sec:external-complementarity}
Finally, we place PHYBORA's observed solver responses alongside sampled problems from COCO/BBOB~\cite{hansen2021coco}, GNBG~\cite{yazdani2023gnbg}, and MA-BBOB~\cite{vermetten2025mabbob}. The comparison examines optimizer-response diversity, finite-budget difficulty regimes, and the diagnostic characteristics represented by the sampled benchmark populations. Each reference framework contributes 24 configurations in each of $D=5$ and $D=10$, while the PHYBORA sample reuses 40 held-out identity sources per dimension. The same four reference optimizers are evaluated with eight repetitions and a cap of $200D$ objective evaluations, using source-normalized optimum gaps and a common $10^{-2}$ quality target. The experiment adds 4,608 external optimizer trials, without repeating the existing PHYBORA runs. These are deliberately finite samples from different problem populations; matched budgets and score definitions do not make those populations equally difficult.

\begin{table}[!htbp]
\centering
\caption{Source-averaged target attainment (\%) in $D=5$ and $D=10$ under the same $200D$ evaluation cap and normalized target $g\le10^{-2}$. The distinct framework source populations are not matched.}\label{tab:external-10d}
\small
\setlength{\tabcolsep}{6pt}
\begin{tabular}{@{}llrrrr@{}}
\toprule
$D$ & Framework & CMA-ES & DE & ES & Random \\
\midrule
5 & PHYBORA & 75.9 & 75.0 & 73.1 & 59.7 \\
5 & BBOB & 76.0 & 65.6 & 62.5 & 37.0 \\
5 & GNBG & 99.0 & 100.0 & 99.0 & 3.1 \\
5 & MA-BBOB & 90.6 & 88.0 & 79.7 & 12.5 \\
\addlinespace[2pt]
10 & PHYBORA & 70.3 & 62.2 & 62.8 & 42.2 \\
10 & BBOB & 69.3 & 45.3 & 44.8 & 16.7 \\
10 & GNBG & 99.5 & 93.8 & 96.4 & 0.0 \\
10 & MA-BBOB & 96.9 & 36.5 & 66.1 & 0.0 \\
\bottomrule
\end{tabular}
\end{table}

The source-averaged attainment profiles in Table~\ref{tab:external-10d} reveal distinct algorithm-dependent performance characteristics across the sampled benchmark populations. More relevant to incremental diagnostic coverage is whether PHYBORA produces solver-response \emph{patterns} absent from the reference portfolio. Using a ternary signature of the six pairwise optimizer-score relations with differences within $10^{-3}$ treated as ties, the estimated rarefied fraction of absent PHYBORA signatures is $0\%$ in five dimensions and $5\%$ in ten. The latter fraction comes from two easy Landau sources and disappears when the tie tolerance increases to $2\times10^{-3}$. These findings distinguish optimizer-response diversity from the structural capabilities of a benchmark generator. Similar optimizer rankings can arise from landscapes
governed by different underlying mechanisms. PHYBORA provides explicit physical-energy controls, analytical structural guarantees, and matched nonlinear coordinate representations for investigating such responses. Its construction therefore enables systematic studies of the relationships between landscape mechanisms, optimization difficulty, and representation sensitivity within established benchmarking protocols. The sampling procedure, scale checks, and sensitivity analysis are detailed in Appendix~\ref{app:external}.

\section{Discussion}
The central distinction of PHYBORA is between \emph{what generates a landscape} and \emph{how the same landscape is represented to an optimizer}. Five finite-dimensional energy constructions provide interpretable mechanisms---convex spring coupling, sextic well multiplicity, periodic pinning, localized disorder, and Landau well transitions---while analytic optima make achieved solution quality directly measurable. Smooth placement and volume-preserving coordinate maps then supply matched alternatives for studying representation without changing the native source or the distribution of objective values under uniform sampling. These structural guarantees do not determine an optimizer's performance; rather, they identify experimental conditions under which observed differences can be interpreted more precisely.

Three findings illustrate the value of this separation. First, exact topological complexity and finite-budget hardness need not coincide: the sextic family has exponentially many local minima yet remains accessible at the primary target. Second, the informative performance indicator depends on the regime: target attainment discriminates algorithms on ten-dimensional disordered fields, while continuous gaps and checkpoint trajectories remain informative when pinned-lattice success saturates at zero. Third, nonlinear coordinate changes can be tested against a mathematical uniform-random-search control, and the observed pooled effects are small rather than uniformly adverse. These observations recommend analyzing generated problems by mechanism, dimension, quality target, and budget, rather than reporting a single aggregated winner or hardness score.

The external comparisons highlight the distinction between optimizer-response diversity and structural benchmarking capabilities. While the sampled response signatures substantially overlap with those of established frameworks,
PHYBORA provides an explicit mathematical relationship between physical-energy mechanisms, landscape structure, and equivalent coordinate representations. This enables controlled investigations of search behavior beyond aggregate optimizer rankings, particularly concerning barrier structure, periodic pinning, spatial disorder, well multiplicity, and representation sensitivity. The present experiments characterize these capabilities for dimensions $D\in\{2,5,10\}$, four reference optimizers, and an evaluation budget of $200D$. The configurable construction provides a foundation for extending these investigations to larger dimensions, additional search mechanisms, and matched single-parameter interventions. More generally, the optimizer study is limited to dimensions $2$, $5$, and $10$, four untuned reference methods, the $200D$ budget, and sampled joint-control recipes. Between-recipe contrasts are not single-parameter causal interventions, and the number of acceptable Landau global minimizers changes with regime. Larger dimensions, different solver portfolios, and tuned or longer-horizon searches may produce different difficulty orderings. These limits specify the scope within which PHYBORA's current diagnostic evidence is established.

\section{Conclusion}
PHYBORA introduces a configurable physics-derived benchmark generator with five energy families, interpretable landscape controls, and known global optima. Its smooth, volume-preserving transformations enable controlled representation variation while preserving stationary-point structure and uniform-sampling fitness distributions. The empirical results reveal contrasting difficulty regimes, dimension- and target-dependent optimizer responses, and limited
systematic sensitivity to the evaluated representation changes. Comparisons with BBOB, GNBG, and MA-BBOB contextualize these findings within established benchmarking frameworks. PHYBORA extends benchmarking capabilities through physically interpretable landscape mechanisms and mathematically controlled representations, enabling systematic investigations of optimization difficulty, algorithm--problem interactions, and representation robustness.

\section*{Acknowledgements}
This research aligns with the long-term vision of ACE — AI, Computation \& Evolution: To Support the Society of the Future (\url{https://ace-ssf.github.io/}) an emerging initiative in AI and computational intelligence. This work is also aligned with our new initative "EcXplain: From Search Dynamics to Testable Explainations" (\url{https://ecxplain.github.io/})

\section*{Funding Statement}
We gratefully acknowledge Polish high-performance computing infrastructure PLGrid (HPC Center: ACK Cyfronet AGH) for providing computer facilities and support within computational grant no. PLG/2026/020158. We gratefully acknowledge the funding support by the program ”Excellence initiative—research university” for the AGH University of Krakow, Poland.%as well as the ARTIQ project(UMO-2021/01/2/ST6/00004 and ARTIQ/0004/2021)

\section*{Code and Data Availability}
The PHYBORA generator, experimental code, and detailed numerical results are available from the public repository at \url{https://github.com/rohitsalgotra/PHYBORA}.

\appendix
\numberwithin{figure}{section}
\numberwithin{table}{section}

\section{Benchmarking Context}\label{app:context}
\begin{table*}[!t]
\centering\caption{Comparison of PHYBORA with established benchmark generators and experimental platforms in terms of problem construction, evaluation emphasis, and scientific capabilities.}\label{tab:position-supp}
\footnotesize\setlength{\tabcolsep}{2.5pt}
\begin{tabularx}{\textwidth}{@{}lXXXX@{}}
\toprule
Resource & Primary role & Problem construction & Evaluation emphasis & Relevance to PHYBORA \\
\midrule
COCO/BBOB & Standardized black-box benchmarking & Structured mathematical functions and instances & Targets, runtime and anytime comparison & Evaluation conventions and general-reference context \\
GNBG & Configurable numerical generator & Parameterized mathematical landscapes & Controlled structural characteristics & Complementary control philosophy, different source mechanisms \\
MA-BBOB & Compositional numerical generator & Affine combinations and shifts of BBOB functions & Structural variation and algorithm-performance response & Related problem-generation objective, contrasting source construction \\
IOHprofiler & Experiment and analysis infrastructure & Extensible benchmark interface & Run logging and statistical/performance analysis & Reusable performance-analysis tools \\
Nevergrad & Optimization and benchmark ecosystem & Synthetic and application-inspired tasks & Broad empirical optimizer behavior & Example of varied task contexts \\ \midrule
PHYBORA (this work) & Physics-derived diagnostic generation & Five energy families; smooth equivalent representations & Known optima, topology/measure invariants, regime and robustness analyses & Additional interpretable controlled problem populations \\
\bottomrule
\end{tabularx}
\end{table*}

\section{Physical-Model Derivations and Barrier Controls}\label{app:physical}
\subsection{Physical foundations of the energy families}
PHYBORA's source families draw on established physical mechanisms, including spring interactions, periodic substrates, spatial defects, and order-parameter transitions. These mechanisms provide the mathematical foundation for constructing configurable optimization landscapes with interpretable structural controls.A scalar displacement $u_i$ around an anchored reference state gives the following nonnegative spring-network potential:
\[
\begin{aligned}
E_{\mathrm{pot}} &= \sum_i\left(\tfrac12 K_i u_i^2+\tfrac14 B_i u_i^4\right)\\
&\quad+\sum_{(i,j)\in\mathcal E}\left[\tfrac12 K_{ij}(u_i-u_j)^2+\tfrac14 B_{ij}(u_i-u_j)^4\right].
\end{aligned}
\]
The elastic source corresponds to this finite-dimensional potential through $a_i=K_i/2$, $b_i=B_i/4$, $k_{ij}=K_{ij}/2$, and $q_{ij}=B_{ij}/4$, with positive anchors and nonnegative edge coefficients. Its random graph specifies interactions without representing a particular specimen. The pinned lattice uses periodic substrate energy and periodic phase coupling rather than the harmonic nearest-neighbor springs of a standard Frenkel--Kontorova chain. The disordered family adds localized squared Gaussian responses rather than a calibrated defect potential. The Landau family is a quartic order-parameter polynomial whose quadratic-sign change produces single and double wells. Finally, the sextic multiwell construction is a polynomial and not the interatomic Morse potential. These choices are deliberate: they yield clear physical analogies, exact optima, and interpretable controls without claiming material-specific validity.

\subsection{Admissible domain, centers, and coordinate scales}
Each source is constructed in the fixed box $\Om_D=[-1,1]^D$, with $D\ge2$ and native coordinates $u_i=(x_i-c_i)/s_i$, $s_i>0$. The seeded centers and scales determine the source's initial geometry. The evaluated spread-center mode situates centers away from the origin and uses sufficiently small scales so that the analytically certified sextic and Landau stationary points remain interior. These are construction-level admissibility constraints, not effects estimated from solver outcomes.

\subsection{Realized sextic barrier control}
For the sextic source, the barrier control $\beta$ enters as $\epsilon=0.025/\beta$, while stiffness scales $w_i$. The low, mid, and high recipes therefore correspond to $\epsilon=0.035714$, $0.025000$, and $0.013889$, respectively. To assess the resulting energy geometry directly, consider the one-coordinate polynomial
\[
q(z;\epsilon,a)=z\big[(z-a^2)^2+\epsilon\big],\qquad
z_{\pm}=\frac{2a^2\pm\sqrt{a^4-3\epsilon}}{3}.
\]
The escape barrier from a side well, divided by its stiffness weight $w_i$, is $\Delta v/w_i=q(z_-)-q(z_+)$: $z_-$ is the intervening scalar maximum and $z_+$ the side minimum. Table~\ref{tab:barrier-realized} evaluates this expression for the 60 tested sextic sources. It verifies control of a defined landscape quantity, independently of optimizer outcomes. Since each recipe also changes stiffness and uses distinct source seeds, the comparison does not isolate a causal effect of the barrier on search performance.
\begin{table}[!t]\centering
\caption{Reconstructed sextic side-well barriers from the immutable 60-source design. $\Delta v/w_i$ factors out each coordinate's stiffness weight. Each row has distinct source seeds.}\label{tab:barrier-realized}
\footnotesize\setlength{\tabcolsep}{3.5pt}
\begin{tabular}{@{}lrrrr@{}}\toprule
Recipe & Sources & $\epsilon$ & Median $\Delta v/w_i$ & Range $\Delta v/w_i$\\\midrule
Low & 21 & 0.035714 & 0.002221 & 0.001309--0.004916\\
Mid & 21 & 0.025000 & 0.004746 & 0.003124--0.006493\\
High & 18 & 0.013889 & 0.007737 & 0.005741--0.010493\\
\bottomrule\end{tabular}\end{table}

\section{Transformation Theory and Random-Search Controls}\label{app:transformation}
\subsection{Smooth compact support and volume conservation}
In one coordinate plane, define $H(r,\varphi)=(r,\varphi+\alpha(r))$. Its polar derivative matrix is triangular:
\[
DH(r,\varphi)=\begin{pmatrix}1&0\\ \alpha'(r)&1\end{pmatrix},\quad\det DH=1.
\]
The Cartesian Jacobian is conjugate through the polar-coordinate chart; the Jacobian determinant is therefore one away from the center, and continuity supplies the center value under a smooth radial profile. The profile is identically zero near the boundary of a compact interior support, ensuring smooth identity matching at the support boundary. The inverse is $(r,\varphi)\mapsto(r,\varphi-\alpha(r))$. Multiple coordinate-pair twists have determinant one by composition, even when their coordinate pairs overlap. Because support lies strictly inside the domain, the entire boundary is fixed.

\subsection{Relation to rotation and representation invariance}
PHYBORA introduces a controlled representation construction that integrates three mathematical properties: nonlinear interior transformations, preservation of a neighborhood of the feasible-box boundary, and a unit Jacobian determinant. This construction extends the representation controls available in conventional benchmarking through rotations and nonlinear variable transformations. A global orthogonal rotation need not map an axis-aligned box to itself, and an arbitrary box-preserving warp need not preserve uniform measure. The resulting matched-coordinate construction is useful because the objective's geometry changes from the solver's perspective while the native source and uniform-sampling baseline remain fixed. The experiments reveal limited systematic sensitivity to the evaluated transformations, illustrating the utility of PHYBORA for assessing optimizer robustness under controlled representation changes.

\subsection{Minimizer placement}
The transport maps a native minimizer $x^\star$ to a target $t$ using finite compactly supported smooth half-turns. These rotations are designed to move the selected coordinates in small controlled hops while staying inside the box. Their composition remains exactly invertible in the mathematical model. Let $T(x^\star)=t$. For any further representation $\Phi$, a global minimizer of the placed objective $F_\Phi(x)=V(T^{-1}(\Phi(x)))$ is $\Phi^{-1}(t)$. In multimodal Landau sources, this is one known minimizer, not the complete minimizer set.

\subsection{Critical-point and uniform-fitness invariance}
If $\Psi$ is a smooth diffeomorphism and $W=V\circ\Psi$, then $\nabla W=D\Psi^\top\nabla V$. Nonsingularity of $D\Psi$ implies that $W$ and $V$ have a bijection between stationary points. At a stationary point $x$,
\[
\nabla^2 W(x)=D\Psi(x)^\top\nabla^2 V(\Psi(x))D\Psi(x).
\]
Sylvester's law of inertia preserves the classification of nondegenerate interior stationary points. If additionally $|\det D\Psi|=1$ and $\Psi(\Om_D)=\Om_D$, then for a uniform $X$, $\Psi(X)$ is uniform. Therefore, for any fixed quality threshold $q$,
\[
\Pr\{W(X)\le q\}=\Pr\{V(X)\le q\}.
\]
For $B$ independent uniform points, $\Pr\{\min_i W(X_i)>q\}=\Pr\{W(X)>q\}^B$ is equal across equivalent representations. This establishes a distributional negative control for uniform random search. It does not imply that two runs sharing the same sequence of \emph{coordinates} have identical best values.

\section{Complete Physical-Control Landscape Gallery}\label{app:physical-controls}
\begin{figure*}[!t]
\centering
\includegraphics[width=\textwidth]{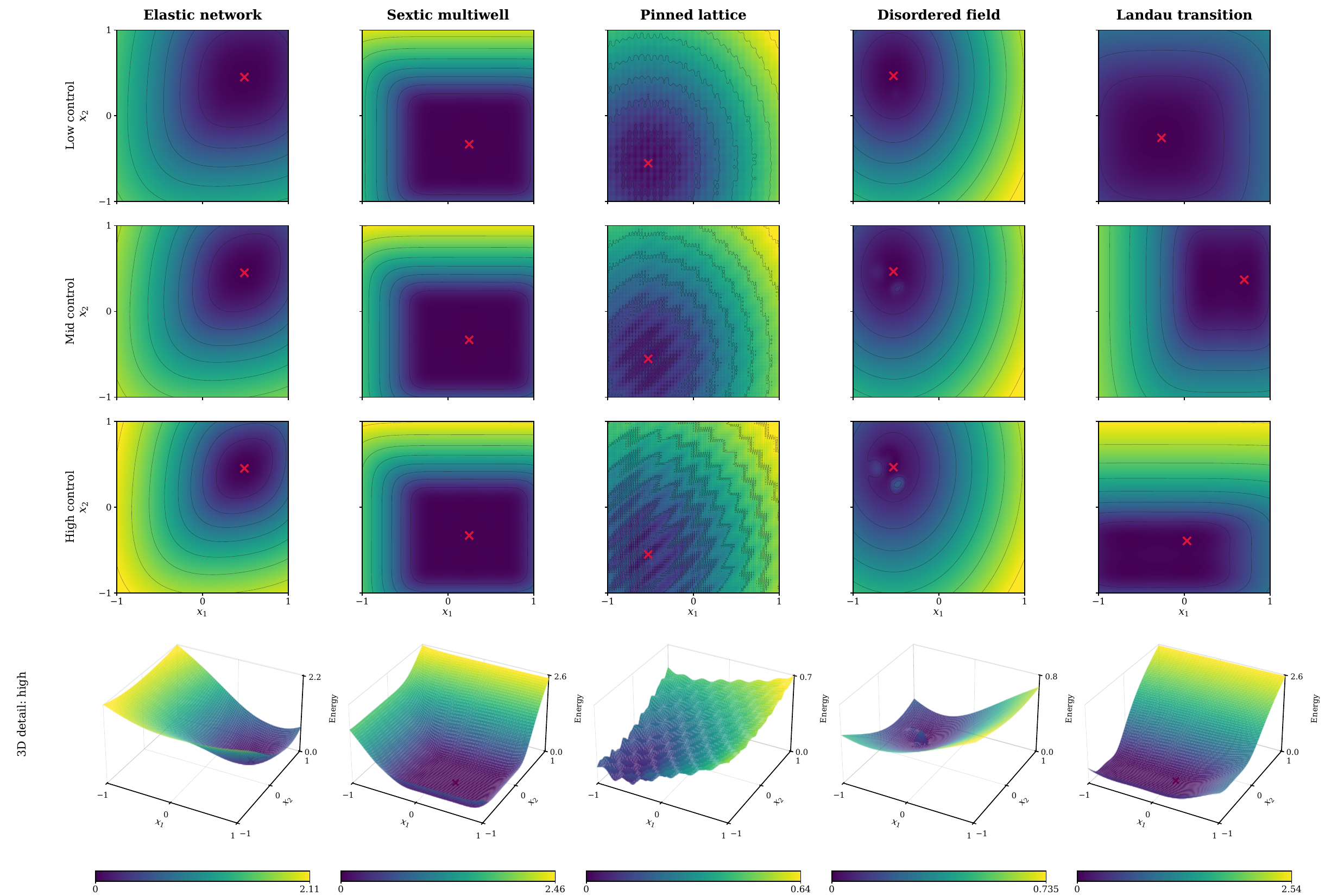}
\caption{Complete $D=2$ comparison of native energy landscapes under low, mid, and high PHYBORA source-control recipes across all five families. The first three rows show the native energy $V$ before placement and representation transformations, and the fourth row shows the high-control energy as a three-dimensional surface. Colors represent $\log_{10}(1+V)$ with one common scale within each family, and red crosses identify a known global minimizer. The same illustrative numeric source-seed label is used across recipes within each family; the distinct Landau well regimes invoke separate deterministic source streams. The panels illustrate changes in the prescribed energy mechanisms, rather than optimizer outcomes.}
\label{fig:supp-five-control-gallery}
\end{figure*}

The gallery makes the controlled mechanisms visible before any optimizer is applied. Increasing elastic-network coefficients changes a convex coupled energy, and sextic coefficients alter side-well barriers without changing the analytically counted stationary-point topology. The pinned-lattice recipes change periodic frequency and interaction strength; disordered-field recipes vary localized response terms; and Landau regimes change the number of equal global wells. The recipes generally modify several parameters and draw different seeded sources. The panels therefore illustrate well-defined \emph{families of constructed energies}, not isolated single-parameter causal experiments.

\section{Extended Experimental Design and Numerical Validation}\label{app:audit}
\begin{figure}[!t]
\centering
\includegraphics[width=0.48\textwidth]{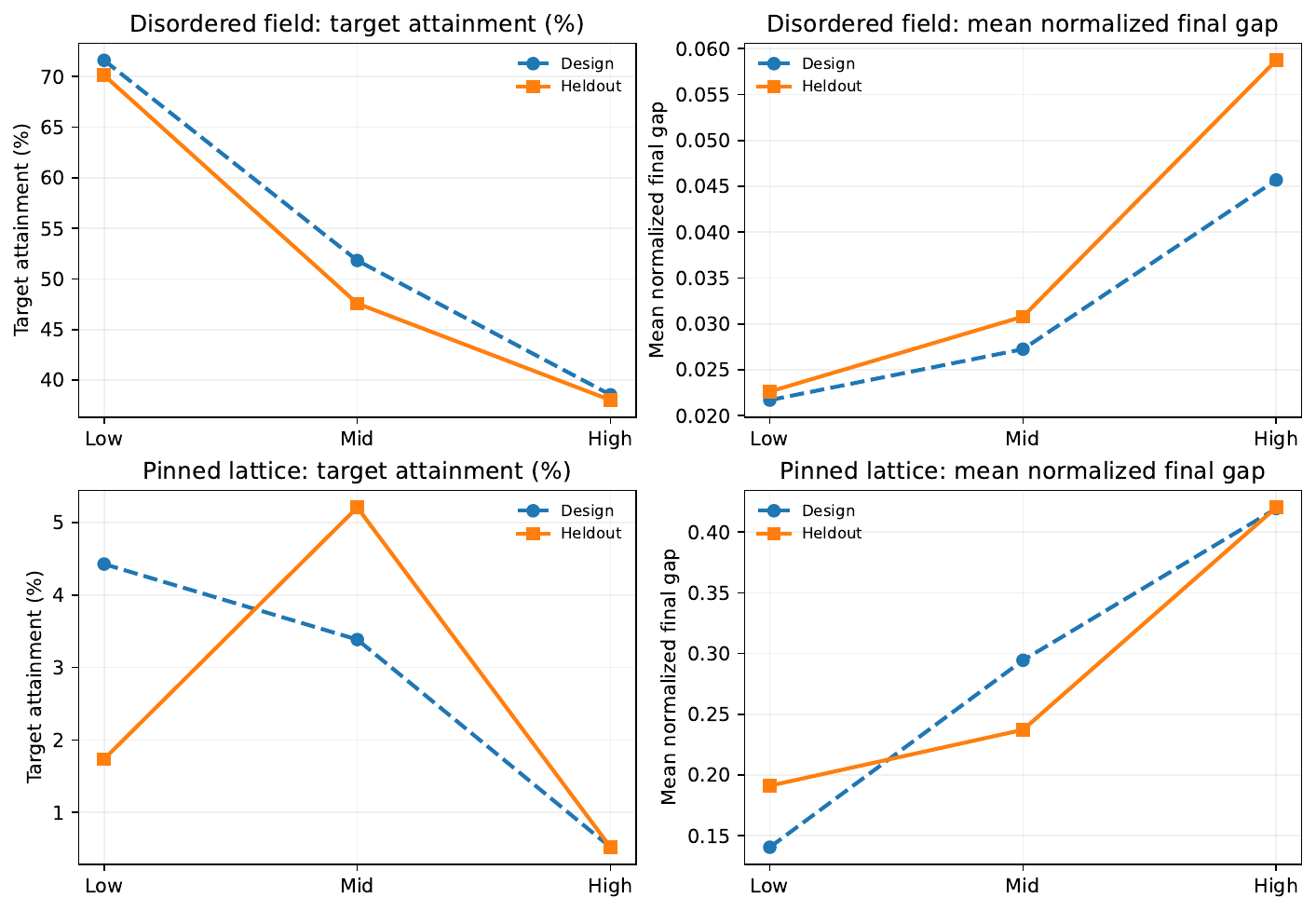}
\caption{Physical-regime associations in disordered-field and pinned-lattice identity problems. Curves aggregate source-level summaries over algorithms and dimensions; solid lines denote held-out sources and dashed lines denote design sources. The recipes change multiple physical parameters and use distinct native seeds, so these contrasts characterize reproducible populations rather than individual-parameter causal effects.}
\label{fig:recipes-control}
\end{figure}

\subsection{Population and recipe matrix}
The study combines five source families, dimensions $D\in\{2,5,10\}$, and 20 independently generated sources per family--dimension cell, giving 300 physical sources. These comprise 180 design and 120 held-out sources. Five representations per two-dimensional source and 13 per five- or ten-dimensional source yield 3,100 configurations. Four solvers with eight repetitions per configuration give 99,200 optimizer trials under a common budget $200D$. The primary target $0.01S$ uses $S=\max\{10^{-8},Q_{0.8}-Q_{0.2}\}$ from 256 seeded uniform native-source probes, kept constant across equivalent representations. The source is the statistical unit for inference, not its associated solver repetitions or representation variants.

The design and held-out split was fixed before outcome analysis as a repeatability check across sampled sources, not a test of transfer to unseen physical systems. The physical-control recipe is deterministically associated with the source-seed label, and most recipes vary several parameters simultaneously. Within each family--dimension cell, the design and held-out sets contain 12 and eight sources, respectively; the held-out recipe allocation is 3/3/2 for low/mid/high. Hence the observed recipe contrasts are associations among source populations, not isolated single-coefficient effects.

\subsection{Numerical validation of generated representations}
The full generated design satisfied the numerical realization checks. Among the 3,100 configurations, the largest errors were $6.50\times10^{-17}$ for the objective at a known minimizer, $1.55\times10^{-15}$ for inverse reconstruction, and $2.68\times10^{-9}$ for deviation of finite-difference Jacobian determinants from unity; source-matched objective differences were zero at the tested points. All instance specifications were reproducible. These observations support the numerical consistency of the tested constructions with their analytic definitions. Table~\ref{tab:qualification} reports overall maxima and Table~\ref{tab:family-qual} resolves the results by energy family. Pointwise finite-difference tests cannot establish global injectivity or conditioning beyond the admissible mathematical construction.

\subsection{Admissibility and coverage of the study design}
The experimental population contains exactly 20 generated sources in each of the 15 family--dimension combinations. Each family contributes 100 representation configurations in $D=2$ and 260 in each of $D=5$ and $D=10$, totaling $5(100+260+260)=3{,}100$. All of these \emph{predefined admissible configurations} were generated and passed the stated checks. This is a result about the designed experiment, not an estimate of the probability that a random unrestricted parameter request will satisfy the generator's admissibility conditions.

\subsection{Analytical dimensional scaling of construction}
The exact critical-point counts do not require enumeration of exponentially many stationary points: separability yields $5^D$ stationary points and $3^D$ local minima symbolically for the sextic family. A single objective evaluation instead sums $D$ coordinate contributions, graph interactions, and at most $\max(4,2D)$ selected disordered-field defects. The work of applying a representation is governed by the number of coordinate-pair maps in the composition. These observations describe construction-level arithmetic scaling; this study does not provide an empirical high-dimensional runtime benchmark. The optimum, domain, and measure guarantees extend to any dimension and parameters satisfying the admissibility assumptions, whereas the reported optimizer experiments cover only $D\in\{2,5,10\}$.

\subsection{Family-resolved qualification and native scale}
\begin{table*}[!t]\centering
\caption{Maximum numerical qualification discrepancies by energy family. Each family contributes 620 admissible representation configurations (100 in $D=2$ and 260 in each of $D=5,10$). Values are maxima for the configurations used in this study.}\label{tab:family-qual}
%\scriptsize
\setlength{\tabcolsep}{15pt}
\begin{tabular}{lrrrrr}
%\begin{tabular}{@{}lrrrrr@{}}
\toprule
Family & Instances & $|F(x^\star)|$ & Inverse error & Paired error & $|\det J-1|$\\\midrule
Elastic network & 620 & 4.46e-30 & 6.66e-16 & 0.0e+00 & 2.68e-09\\
Sextic multiwell & 620 & 8.89e-31 & 8.33e-16 & 0.0e+00 & 1.62e-09\\
Pinned lattice & 620 & 4.31e-31 & 7.77e-16 & 0.0e+00 & 7.16e-10\\
Disordered field & 620 & 1.22e-29 & 6.66e-16 & 0.0e+00 & 1.11e-09\\
Landau transition & 620 & 6.50e-17 & 1.55e-15 & 0.0e+00 & 1.17e-09\\
\bottomrule\end{tabular}
\end{table*}

\begin{table}[!t]\centering
\caption{Native source-scale $S$ (energy units), calculated once per physical source. Medians are over 20 independent source configurations per family--dimension combination; the final column gives the observed range over 60 sources per family.}\label{tab:source-scale}
\scriptsize
\setlength{\tabcolsep}{1pt}
\begin{tabular}{lrrrr}\toprule
Family & 2D median & 5D median & 10D median & Source range\\\midrule
Elastic network & 15 & 88.4 & 180 & 0.853--585\\
Sextic multiwell & 776 & 3.87e+03 & 7.14e+03 & 11.6--3.99e+04\\
Pinned lattice & 0.754 & 1.38 & 2.08 & 0.292--3.98\\
Disordered field & 1.77 & 2.88 & 4.29 & 0.486--8.02\\
Landau transition & 26.9 & 57.7 & 163 & 3.32--302\\
\bottomrule\end{tabular}
\end{table}

The family-specific maxima in Table~\ref{tab:family-qual} show the numerical accuracy obtained for both identity and transformed instances. The native source scale $S$ varies markedly across families (Table~\ref{tab:source-scale}), reflecting different energy terms and coefficient ranges. Every representation of a given source uses the \emph{same} normalization, so the coordinate-robustness comparisons do not inadvertently change their target or gap scale. Across unrelated physical sources, a normalized target remains a protocol-dependent measure rather than a universal common energy difficulty.

\subsection{Optimization implementation, source seeds and protocol checks}
The optimizer panel was selected to span uniform sampling, local mutation, population recombination, and covariance adaptation under one common evaluation horizon. Uniform random search draws each coordinate independently from the box. ES uses single-parent Gaussian mutation with multiplicative step-scale adaptation and box clipping. DE uses SciPy's differential evolution with population multiplier 6, mutation range $[0.5,1.0]$, crossover probability $0.7$, and no polishing. CMA-ES uses bounded search from a seeded mean and initial step size $0.28$, with termination constrained by the objective-evaluation cap. None of the methods uses a prescribed restart policy. The $200D$ horizon and checkpoints at $20D$, $50D$, $100D$, and $200D$ permit controlled finite-budget comparisons; they do not establish persistent hardness at longer horizons or under retuning. First target hits were recorded without automatically stopping a run, and repetition seeds were paired across representations of each source.

Normalized gaps were independently recomputed to check consistency of the reported performance indicators; the largest discrepancy was $6.66\times10^{-16}$. The attainment target and the known zero optimum are distinct criteria. About $0.0252\%$ of design trials and $0.0101\%$ of held-out trials ended before the nominal budget, so the comparisons are effectively fixed-budget for almost all runs. For the few early-terminated trials, only incumbent values observed before termination enter the reported terminal statistics.

\subsection{Scope and statistical dependencies}
Pseudorandom source streams are indexed by family, dimension, source seed, and regime, so identical numeric seed labels across different design cells do not generate identical underlying random draws. Grouping by numeric label can nevertheless provide a conservative sensitivity check, particularly with only eight held-out labels per cell. The main uncertainty analysis uses physical sources as replication units. Since recipe levels change several physical coefficients and are not paired by native source, the observed source-population contrasts do not identify individual-parameter effects. The evaluated dimensions, solvers, budgets, and source recipes define the empirical scope; other dimensions, noisy observations, and constraints beyond the box are outside this study.

\section{Extended Difficulty and Optimizer Diagnostics}\label{app:regimes}
\begin{table}[!t]\centering\caption{Identity-representation held-out target attainment (\%) versus dimension, averaged descriptively over four optimizers.}\label{tab:dimensions}
%\footnotesize
\setlength{\tabcolsep}{15pt}
\begin{tabular}{@{}lrrr@{}}\toprule
Family & $D=2$ & $D=5$ & $D=10$\\\midrule
Sextic multiwell & 100.0 & 100.0 & 100.0\\
Landau transition & 100.0 & 100.0 & 96.5\\
Elastic network & 100.0 & 99.2 & 80.9\\
Disordered field & 85.9 & 55.5 & 19.5\\
Pinned lattice & 8.2 & 0.0 & 0.0\\\bottomrule
\end{tabular}\end{table}

Pinned-lattice terminal gaps illustrate why continuous quality complements a low-success regime: their held-out means increase from $0.1912$ to $0.2373$ and $0.4202$ under the low, mid, and high recipes. Figure~\ref{fig:recipes-control} shows comparable design and held-out trends for pinned-lattice gaps and disordered-field attainment. These results characterize differences among predefined source populations under the common protocol, not independent manipulations of single physical coefficients.

\subsection{Algorithm-resolved performance and dimension effects}
Tables~\ref{tab:alg-dim-success} and~\ref{tab:alg-dim-score} resolve the family summaries by dimension and algorithm. Each cell represents eight independently generated held-out sources and eight runs per optimizer on each source. Ten-dimensional disordered fields show a pronounced CMA-ES versus DE difference in primary-target attainment ($51.6\%$ versus $10.9\%$), whereas every tested solver misses that target on ten-dimensional pinned lattices. The continuous terminal scores nevertheless distinguish solver outcomes on the latter family. Together, the two tables illustrate why target attainment and final-gap quality should be reported together.

\begin{table}[!t]\centering
\caption{Held-out identity-representation target attainment (\%) resolved by energy family, dimension, and algorithm. Each cell aggregates eight independently generated physical sources and eight solver repetitions per source ($64$ trials); target $g\le 10^{-2}$.}\label{tab:alg-dim-success}
\scriptsize
\renewcommand{\arraystretch}{1.04}
\begin{tabular}{@{}lrrrrr@{}}\toprule
Family & $D$ & CMA-ES & DE & ES & Random\\\midrule
Elastic network & 2 & 100.0 & 100.0 & 100.0 & 100.0\\
Elastic network & 5 & 100.0 & 100.0 & 100.0 & 96.9\\
Elastic network & 10 & 100.0 & 100.0 & 98.4 & 25.0\\
Sextic multiwell & 2 & 100.0 & 100.0 & 100.0 & 100.0\\
Sextic multiwell & 5 & 100.0 & 100.0 & 100.0 & 100.0\\
Sextic multiwell & 10 & 100.0 & 100.0 & 100.0 & 100.0\\
Pinned lattice & 2 & 6.2 & 12.5 & 7.8 & 6.2\\
Pinned lattice & 5 & 0.0 & 0.0 & 0.0 & 0.0\\
Pinned lattice & 10 & 0.0 & 0.0 & 0.0 & 0.0\\
Disordered field & 2 & 82.8 & 85.9 & 87.5 & 87.5\\
Disordered field & 5 & 79.7 & 75.0 & 65.6 & 1.6\\
Disordered field & 10 & 51.6 & 10.9 & 15.6 & 0.0\\
Landau transition & 2 & 100.0 & 100.0 & 100.0 & 100.0\\
Landau transition & 5 & 100.0 & 100.0 & 100.0 & 100.0\\
Landau transition & 10 & 100.0 & 100.0 & 100.0 & 85.9\\
\bottomrule\end{tabular}
\end{table}

\begin{table}[!t]\centering
\caption{Held-out identity-representation mean terminal score $z=\log_{10}(1+g)$ by energy family, dimension and algorithm; smaller is better. The same $64$ trials underlie each cell. These continuous scores distinguish optimizers when a binary target saturates.}\label{tab:alg-dim-score}
\scriptsize
\renewcommand{\arraystretch}{1.04}
\begin{tabular}{@{}lrrrrr@{}}\toprule
Family & $D$ & CMA-ES & DE & ES & Random\\\midrule
Elastic network & 2 & 0.00050 & 0.00025 & 0.00034 & 0.00025\\
Elastic network & 5 & 0.00014 & 0.00013 & 0.00015 & 0.00144\\
Elastic network & 10 & 0.00024 & 0.00065 & 0.00063 & 0.00771\\
Sextic multiwell & 2 & 0.00001 & 0.00001 & 0.00001 & 0.00001\\
Sextic multiwell & 5 & 0.00000 & 0.00000 & 0.00000 & 0.00001\\
Sextic multiwell & 10 & 0.00000 & 0.00001 & 0.00001 & 0.00008\\
Pinned lattice & 2 & 0.02762 & 0.01856 & 0.03895 & 0.02803\\
Pinned lattice & 5 & 0.05357 & 0.06338 & 0.07619 & 0.10464\\
Pinned lattice & 10 & 0.11564 & 0.16339 & 0.19852 & 0.23359\\
Disordered field & 2 & 0.00338 & 0.00258 & 0.00264 & 0.00233\\
Disordered field & 5 & 0.00354 & 0.00377 & 0.00519 & 0.02522\\
Disordered field & 10 & 0.00618 & 0.01398 & 0.01686 & 0.08308\\
Landau transition & 2 & 0.00014 & 0.00003 & 0.00009 & 0.00006\\
Landau transition & 5 & 0.00005 & 0.00006 & 0.00008 & 0.00069\\
Landau transition & 10 & 0.00004 & 0.00013 & 0.00011 & 0.00228\\
\bottomrule\end{tabular}
\end{table}

\subsection{Source-to-source dispersion}
Difficulty varies not only between named energy families but also among separately generated sources within a family. Table~\ref{tab:source-dispersion} summarizes this heterogeneity after forming one mean score for each physical source from its algorithm-specific repeated-run means. The distributional summaries therefore reflect variation across generated problems, rather than artificially increasing sample size by treating 32 source-associated optimizer runs as independent sources.

\begin{table*}[!t]\centering
\caption{Between-source variation on the held-out identity problems. For each source $s$, $\bar z_s$ averages the four algorithm-specific mean scores, each itself averaged over eight runs. Quantiles and ranges therefore use eight physical sources per family--dimension cell; source hit range is over the corresponding four-algorithm average.}\label{tab:source-dispersion}
\scriptsize
\setlength{\tabcolsep}{15pt}
\begin{tabular}{@{}lrrrrr@{}}\toprule
Family & $D$ & Median $\bar z_s$ & IQR $\bar z_s$ & Range $\bar z_s$ & Source hit range (\%)\\\midrule
Elastic network & 2 & 0.00023 & 0.00013--0.00048 & 0.00005--0.00079 & 100.0--100.0\\
Elastic network & 5 & 0.00042 & 0.00031--0.00056 & 0.00021--0.00092 & 93.8--100.0\\
Elastic network & 10 & 0.00244 & 0.00139--0.00319 & 0.00103--0.00344 & 71.9--96.9\\
Sextic multiwell & 2 & 0.00000 & 0.00000--0.00000 & 0.00000--0.00008 & 100.0--100.0\\
Sextic multiwell & 5 & 0.00000 & 0.00000--0.00000 & 0.00000--0.00002 & 100.0--100.0\\
Sextic multiwell & 10 & 0.00002 & 0.00001--0.00004 & 0.00000--0.00005 & 100.0--100.0\\
Pinned lattice & 2 & 0.02421 & 0.01767--0.03281 & 0.00551--0.07797 & 0.0--43.8\\
Pinned lattice & 5 & 0.07089 & 0.05703--0.08755 & 0.05633--0.10036 & 0.0--0.0\\
Pinned lattice & 10 & 0.16328 & 0.12836--0.19285 & 0.11298--0.30239 & 0.0--0.0\\
Disordered field & 2 & 0.00236 & 0.00151--0.00317 & 0.00109--0.00646 & 21.9--100.0\\
Disordered field & 5 & 0.00706 & 0.00577--0.01037 & 0.00464--0.02416 & 9.4--75.0\\
Disordered field & 10 & 0.02719 & 0.02014--0.03678 & 0.01248--0.05158 & 0.0--62.5\\
Landau transition & 2 & 0.00006 & 0.00004--0.00009 & 0.00000--0.00022 & 100.0--100.0\\
Landau transition & 5 & 0.00022 & 0.00011--0.00032 & 0.00007--0.00040 & 100.0--100.0\\
Landau transition & 10 & 0.00050 & 0.00030--0.00075 & 0.00022--0.00164 & 81.2--100.0\\
\bottomrule\end{tabular}
\end{table*}

\subsection{Budget-resolved solver behavior}
Table~\ref{tab:budget-checkpoints} gives the complete four-optimizer checkpoint profiles for the two ten-dimensional families examined in Fig.~\ref{fig:anytime}. Every reported cell has complete recorded coverage. Because only scheduled incumbent values were retained, these figures describe finite-budget search progress rather than an inferred continuous-time or evaluation-time-to-target distribution.

\begin{table}[!t]\centering
\caption{Held-out identity mean incumbent normalized gaps at recorded checkpoints in $D=10$ (lower is better). Each cell averages eight sources and eight runs; checkpoint coverage is 100\% for all entries shown. All checkpoints refer to actual saved evaluations, not interpolated trajectories.}\label{tab:budget-checkpoints}
\scriptsize
\setlength{\tabcolsep}{4pt}
\begin{tabular}{@{}llrrrr@{}}\toprule
Family & Optimizer & $20D$ & $50D$ & $100D$ & $200D$\\\midrule
Disordered field & CMA-ES & 0.0947 & 0.0347 & 0.0192 & 0.0144\\
Disordered field & DE & 0.2197 & 0.1166 & 0.0603 & 0.0330\\
Disordered field & ES & 0.0978 & 0.0628 & 0.0507 & 0.0403\\
Disordered field & Random & 0.3126 & 0.2624 & 0.2334 & 0.2138\\
Pinned lattice & CMA-ES & 0.6109 & 0.5142 & 0.4481 & 0.3192\\
Pinned lattice & DE & 0.7513 & 0.6129 & 0.5270 & 0.4731\\
Pinned lattice & ES & 0.7834 & 0.6704 & 0.6409 & 0.6160\\
Pinned lattice & Random & 0.9054 & 0.8221 & 0.7645 & 0.7345\\
\bottomrule\end{tabular}
\end{table}

\subsection{Matched geometric-control evidence}
The geometry intervention isolates the effect of representation strength from changes in physical-source parameters. For 1,400 matched geometries, the same 256 uniformly chosen probe points were transformed at strengths $0.8$ and $1.4$. Mean RMS coordinate displacement increased from $0.033128$ to $0.056737$; it increased in 1,398 pairs, was unchanged in two pairs with no sampled points in active support, and decreased in none. The geometries comprise 600 local, 400 disjoint, and 400 overlapping cases. This demonstrates a controlled response in \emph{representation geometry}, not a monotone response in optimizer difficulty.

\subsection{Within-family source-level heterogeneity}
The source-level analysis assigns one aggregate outcome to each independently generated held-out physical source. Each family contributes 24 such sources, eight per dimension; the four optimizer means and their repeated runs are measurements associated with those same sources. Disordered-field sources show broad variation in final quality, and some pinned-lattice sources retain large gaps at the primary budget. This heterogeneity is scientifically relevant because source averages conceal ranges of solver behavior, but it does not identify a causal contribution of any individual physical coefficient.

\section{Representation Robustness and Information Diagnostics}\label{app:representation}
\begin{table}[!t]\centering\caption{Mean source-level paired transformed-minus-identity effects on $\log_{10}(1+g)$ and source-bootstrap 95\% intervals.}\label{tab:repr}\footnotesize
\begin{tabular}{@{}llrrr@{}}\toprule
Split & Algorithm & Mean & Lower & Upper\\\midrule
Design & CMA-ES & $+0.000019$ & $-0.000459$ & $+0.000717$\\
Design & DE & $+0.000147$ & $-0.000090$ & $+0.000410$\\
Design & ES & $+0.000383$ & $-0.000158$ & $+0.000892$\\
Design & Random & $+0.000014$ & $-0.000130$ & $+0.000152$\\
Held-out & CMA-ES & $-0.000326$ & $-0.000735$ & $+0.000007$\\
Held-out & DE & $+0.000118$ & $-0.000226$ & $+0.000462$\\
Held-out & ES & $-0.000193$ & $-0.000774$ & $+0.000349$\\
Held-out & Random & $+0.000161$ & $-0.000067$ & $+0.000411$\\\bottomrule
\end{tabular}\end{table}

Absolute same-seed score differences require a stochastic reference. Uniform random search has exactly invariant outcome distributions across admissible representations, although its paired sample paths generally do not coincide. The near-zero signed effects in both source populations and held-out confidence intervals encompassing zero indicate limited systematic representation sensitivity among the evaluated optimizers. The controlled variation of twist strength enables representation robustness to be investigated independently of changes in the underlying physical source, providing a mathematical basis for assessing optimizer sensitivity to coordinate geometry.

\subsection{Algorithm-ranking stability across representations}
Rank-based robustness was also evaluated using practical-tie thresholds. At tolerance $0.01$, four of 1,690 eligible held-out pairwise comparisons reverse algorithm ordering, and at tolerance $0.03$ none of 1,041 eligible comparisons reverse. Only pairs distinguishable at the chosen tolerance enter these denominators. These figures complement the signed and absolute score effects; they are not unconditional probabilities of ranking reversal across all generated instances.

\subsection{Representation sensitivity by family and dimension}
Table~\ref{tab:repr-family-dimension} disaggregates observed absolute representation-score changes by source family and dimension. The magnitude of a paired difference should be interpreted alongside the source's identity-representation baseline and the signed-effect analysis. A near-zero mean signed effect is compatible with nonzero changes on individual matched runs, and a large raw absolute change need not imply a disproportionately large effect relative to baseline problem difficulty.

\begin{table}[!t]\centering
\caption{Descriptive held-out representation sensitivity at the family--dimension level. Each entry averages the per-source, per-algorithm mean absolute transformed-minus-identity score change over eight independent physical sources and four algorithms; it is not a causal effect size and does not treat the four algorithm measurements as independent sources.}\label{tab:repr-family-dimension}
\scriptsize
\setlength{\tabcolsep}{4pt}
\begin{tabular}{@{}lrrrr@{}}\toprule
Family & $D$ & Mean $|\Delta z|$ & Identity mean $z$ & Sources\\\midrule
Elastic network & 2 & 0.000056 & 0.000336 & 8\\
Elastic network & 5 & 0.000047 & 0.000463 & 8\\
Elastic network & 10 & 0.000144 & 0.002307 & 8\\
Sextic multiwell & 2 & 0.000002 & 0.000011 & 8\\
Sextic multiwell & 5 & 0.000001 & 0.000005 & 8\\
Sextic multiwell & 10 & 0.000001 & 0.000024 & 8\\
Pinned lattice & 2 & 0.002714 & 0.028291 & 8\\
Pinned lattice & 5 & 0.004391 & 0.074443 & 8\\
Pinned lattice & 10 & 0.006884 & 0.177788 & 8\\
Disordered field & 2 & 0.000293 & 0.002732 & 8\\
Disordered field & 5 & 0.000924 & 0.009429 & 8\\
Disordered field & 10 & 0.001652 & 0.030025 & 8\\
Landau transition & 2 & 0.000010 & 0.000080 & 8\\
Landau transition & 5 & 0.000023 & 0.000221 & 8\\
Landau transition & 10 & 0.000042 & 0.000638 & 8\\
\bottomrule\end{tabular}
\end{table}

\subsection{Paired-source diagnostic examples}
\begin{figure}[!t]
\centering
\includegraphics[width=0.48\textwidth]{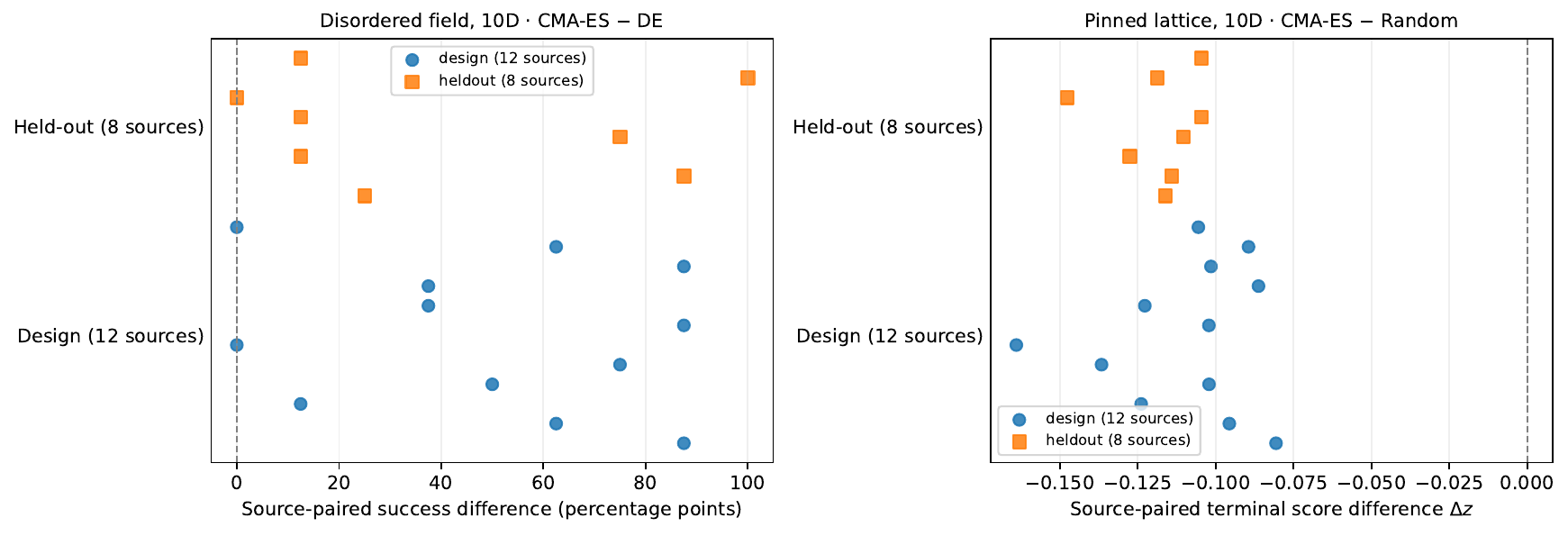}
\caption{Source-paired optimizer contrasts in two 10-D families. Each marker represents one physical source after averaging eight optimization repetitions per algorithm; circles denote 12 design sources and squares denote eight held-out sources. Left: success-rate difference (CMA-ES minus DE) in disordered field; right: terminal score difference (CMA-ES minus Random Search) in pinned lattice, where smaller $z$ is better. The vertical dashed line is zero. The layout intentionally displays source-to-source variation, rather than treating repeated optimizer runs as independent evidence.}
\label{fig:paired-source-diagnostic}
\end{figure}

The two diagnostic comparisons in Table~\ref{tab:paired-diagnostics} are formed by averaging repeated trials within each physical source and then contrasting algorithms on that same source. Figure~\ref{fig:paired-source-diagnostic} displays these individual source differences for the design and held-out populations. Their value is to show consistency and heterogeneity across source constructions; the post hoc selection of the comparisons remains exploratory.

\subsection{Source-grouped prediction}
The auxiliary prediction experiment asks whether finite-budget information descriptors improve estimates of representation-induced score changes on previously unseen source groups. Its 11,160 observations are evaluated by source-grouped cross-validation, with source-balanced regression metrics. Table~\ref{tab:prediction} shows that neither the structural-only nor the information-augmented model achieves positive source-weighted predictive $R^2$ in the evaluated setting. Information-augmented features were not available for the independent held-out set, so that comparison is confined to design cross-validation; the separate structural-only held-out test also fails. Overall, we conclude that the predictive utility depends on the descriptors and evaluated conditions.

\begin{table}[!t]\centering\caption{Source-weighted predictive $R^2$ of representation-effect models. Negative values indicate inferior performance to the corresponding evaluation-set mean benchmark.}\label{tab:prediction}\footnotesize
\setlength{\tabcolsep}{25pt}
\begin{tabular}{@{}lr@{}}\toprule
Model and evaluation & $R^2$\\\midrule
Design: zero-change baseline & $-0.0012$\\
Design: structural only & $-0.0029$\\
Design: structural + information & $-0.0522$\\
Held-out: zero-change baseline & $-0.0003$\\
Held-out: structural only & $-0.0215$\\\bottomrule
\end{tabular}\end{table}

\section{External Benchmark Complementarity: Full Protocol and Diagnostics}\label{app:external}
\label{sec:supp-external}
\subsection{Prespecified sampling and common evaluation}
The external comparison asks whether PHYBORA adds solver-response patterns not already observed in a sampled reference portfolio. BBOB contributes its 24 canonical functions with one reproducible instance per dimension; GNBG supplies 24 generated configurations per dimension with component counts from $\{1,2,5\}$; and MA-BBOB supplies 24 weighted-combination configurations per dimension. At $D\in\{5,10\}$, all external configurations are evaluated by the four reference optimizers with eight repetitions and a maximum budget $200D$. This gives 144 external problem configurations, 4,608 optimizer trials, and $6{,}893{,}958$ actual objective evaluations. Among the external runs, 101 CMA-ES trials stop before the nominal cap after attaining the target; their actual terminal observations are used.

The corresponding PHYBORA comparison uses 40 previously evaluated held-out identity sources at each dimension, totaling 80 sources and 2,560 existing optimizer trials. Each external source has gap $g=\max\{b-F^\star,0\}/S$, with $S=\max\{10^{-8},Q_{0.8}-Q_{0.2}\}$ from 256 seeded uniform probes; PHYBORA retains its original source-specific scale. The common primary target is $g\le10^{-2}$, and $z=\log_{10}(1+g)$ describes continuous final quality. These conventions standardize measurement but cannot make different benchmark populations equally difficult or directly physically comparable.

\subsection{Sampled-framework performance profiles}
\begin{figure}[!t]
\centering
\includegraphics[width=.485\textwidth]{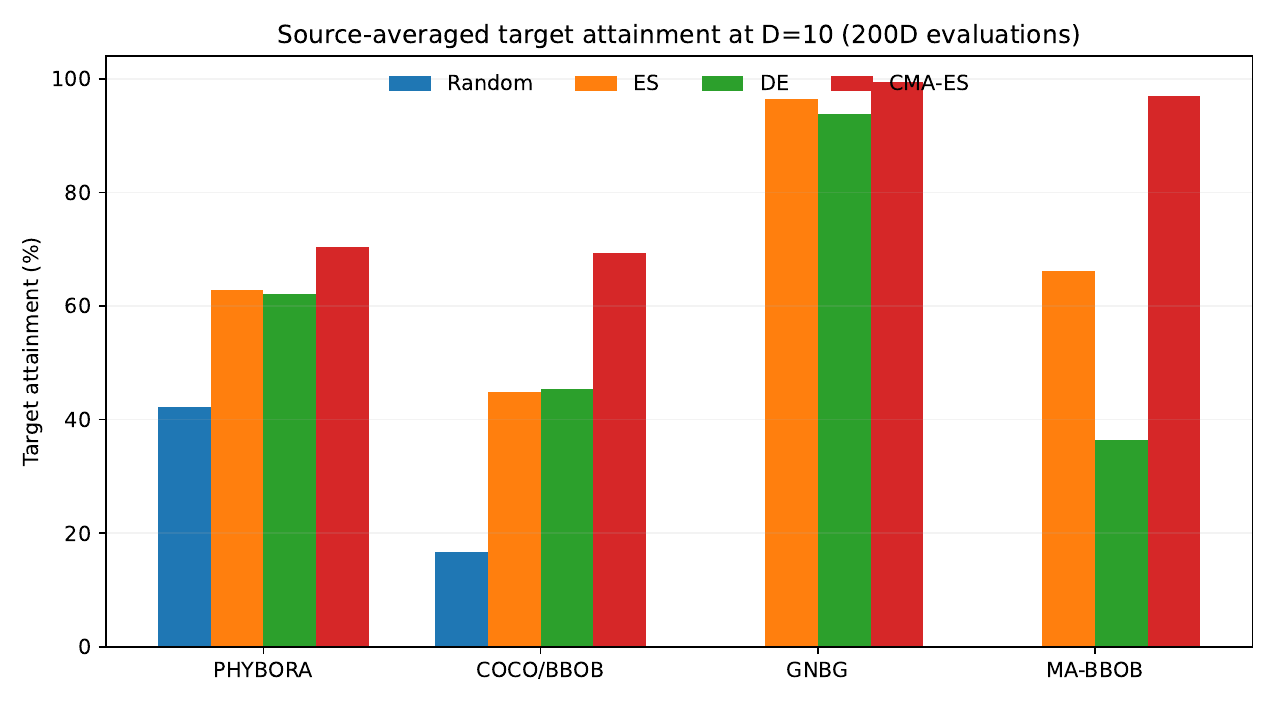}\hfill
\includegraphics[width=.485\textwidth]{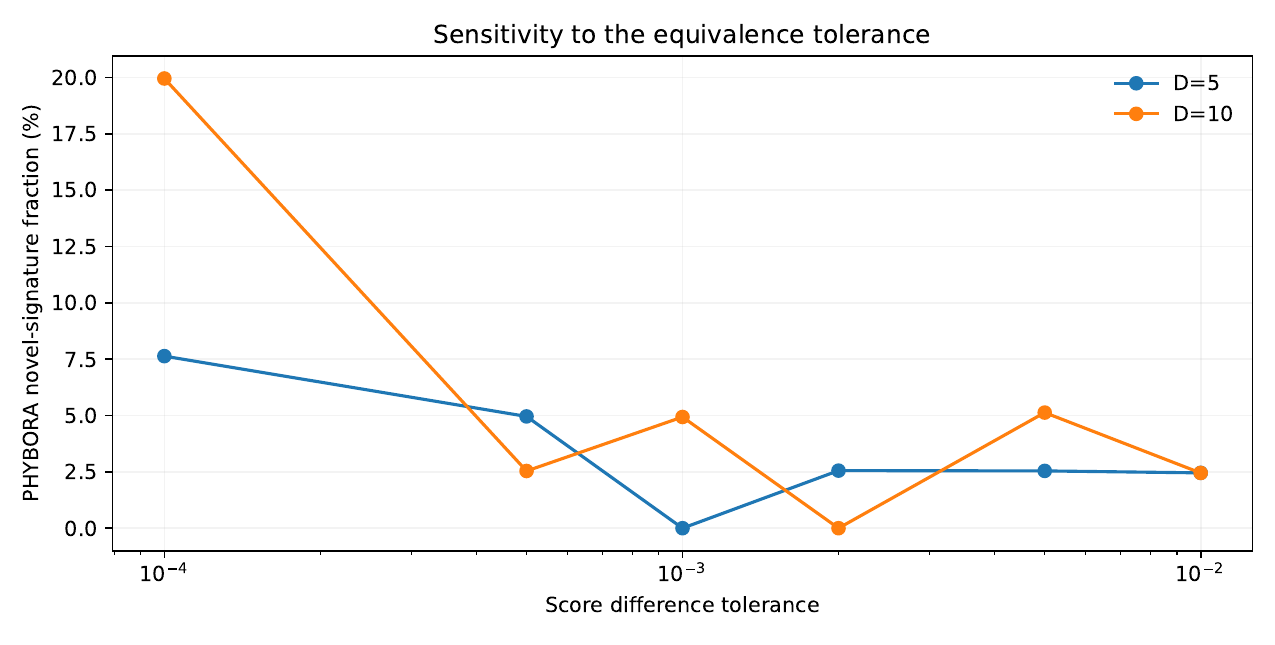}
\caption{External-complementarity diagnostics. Left: source-averaged 10D target attainment for the tested optimizers and sampled benchmark collections. Right: exploratory sensitivity of absent ternary response-signature coverage to the practical-tie tolerance.}
\label{fig:external-supp-results}
\end{figure}

Table~\ref{tab:external-10d} presents target attainment by framework and dimension, and Fig.~\ref{fig:external-supp-results}(a) illustrates ten-dimensional profiles. In PHYBORA, 23 of the 40 sampled held-out identity sources in five dimensions and 14 of 40 in ten have success in every observed run across the solver panel; eight and nine sources, respectively, have no observed successes. Comparable success saturation occurs in the reference samples. These endpoints indicate a range of observed performance regimes but do not by themselves establish that one generator discriminates algorithms more effectively.

\subsection{Incremental response-signature coverage}
To compare response diversity beyond average attainment, we encode the six pairwise relations among four solver mean $z$ scores for each source. A difference of magnitude at most $\delta=10^{-3}$ is treated as a practical tie; otherwise the signed relation is recorded. Each problem is thus represented by a six-entry ternary signature. We repeatedly select 24 sources per framework and dimension and measure the fraction of a framework's signatures absent from the other three sampled frameworks. The 2,000 source-selection draws provide a rarefied descriptive \emph{coverage index} conditional on the available sources and chosen tie threshold. It is not a confirmatory test or a universal measure of benchmark quality.

\begin{table}[!t]
\centering
\caption{Rarefied fraction (\%) of source-level ternary optimizer-response signatures absent from the sampled other-framework portfolio, using $\delta=10^{-3}$.}
\label{tab:external-supp-signatures}
\setlength{\tabcolsep}{30pt}
\begin{tabular}{@{}lrr@{}}
\toprule
Framework & $D=5$ & $D=10$ \\
\midrule
PHYBORA & 0.0 & 5.0 \\
BBOB & 22.5 & 12.5 \\
GNBG & 1.6 & 8.3 \\
MA-BBOB & 5.8 & 2.0 \\
\bottomrule
\end{tabular}
\end{table}

At $\delta=10^{-3}$, PHYBORA has no signatures absent from the sampled reference portfolio in five dimensions and a rarefied absent-signature fraction of approximately $5\%$ in ten. The two ten-dimensional sources associated with absent signatures are easy Landau problems on which all four methods attain the primary target. Increasing the tie tolerance to $2\times10^{-3}$ removes the observed PHYBORA-specific signature pattern. The evidence therefore indicates substantial overlap in the tested response space and little threshold-robust incremental coverage.

\subsection*{Scale check, reproducibility, and interpretation}
We also checked whether normalized source descriptors remained consistent when reusing the PHYBORA runs. Some exploratory external-comparison descriptors had initially been computed with fresh uniform-probe estimates of the PHYBORA source scale, rather than the source-specific scale used in the original optimization experiment. Re-evaluating the 80 PHYBORA descriptors with their fixed original scales changed 17 exploratory probe-hit fractions, but no optimizer outcome, target-attainment result, or response-signature statistic. The external analyses above use these consistent source-specific scales. The check matters because normalization must remain fixed when an objective is compared across representations or analyses.

The external evidence is conditional on one instance per BBOB function and the selected GNBG and MA-BBOB configurations, rather than representative sampling of all possible problems these frameworks can generate. Likewise, only PHYBORA's identity coordinates enter this external experiment. The 2,000 rarefaction draws describe sensitivity to source selection \emph{within the fixed sample}; they cannot support inference over unlimited generator populations. The four-solver analysis reveals substantial overlap in optimizer-response signatures across the sampled benchmark frameworks. PHYBORA extends the available experimental capabilities through physically interpretable source mechanisms and mathematically equivalent nonlinear representations, enabling controlled investigations of the landscape structures and coordinate geometries underlying optimizer behavior.

\section{Using the PHYBORA Generator}\label{app:reproduction}
\subsection*{Constructing an instance}

A PHYBORA instance consists of a callable objective on $[-1,1]^D$, an analytically certified zero-valued optimum, a known global minimizer, and a reproducible specification of its physical source and coordinate maps. In a physical-control study, the researcher varies the family, source parameters, regime, or source seed to generate new problems. In a representation study, the physical source and placement are held fixed while the identity or a nonlinear map is selected; optimizer settings and budgets can then be matched across these equivalent descriptions. The source specification fixes $(f,D,\theta,\xi)$, the placement seed fixes $T$, and representation pattern, geometry seed, and strength specify $\Phi$. These choices determine the optimization instance, while separate optimizer seeds specify repeated trials on that instance. Algorithm~\ref{alg:phybora-generation} gives the construction once in the main paper.

\small
\bibliographystyle{unsrtnat}
\bibliography{references}
\end{document}